\documentclass{article}

\usepackage[T1]{fontenc}
\usepackage{microtype}
\usepackage{graphicx}
\usepackage{booktabs}
\usepackage{amsmath}
\usepackage{amssymb}
\usepackage{amsthm}
\usepackage{hyperref}

\usepackage[preprint]{icml2026}

\makeatletter
\renewcommand{\printAffiliationsAndNotice}[1]{\global\icml@noticeprintedtrue%
  \stepcounter{@affiliationcounter}%
  {\let\thefootnote\relax\footnotetext{\hspace*{-\footnotesep}\ificmlshowauthors #1\fi%
      \forloop{@affilnum}{1}{\value{@affilnum} < \value{@affiliationcounter}}{%
        \textsuperscript{\arabic{@affilnum}}\ifcsname @affilname\the@affilnum\endcsname%
          \csname @affilname\the@affilnum\endcsname%
        \else
          {\bf AUTHORERR: Missing \textbackslash{}icmlaffiliation.}%
        \fi
      }.%
      \ifdefined\icmlcorrespondingauthor@text
         { }Correspondence to: \icmlcorrespondingauthor@text.%
      \fi

      \ \\
      \Notice@String
    }%
  }%
}
\makeatother

\newcommand{\CrCAlwaysPost}{4.12}

\newcommand{\CrCAlwaysPostRate}{100.0\%}

\newcommand{\CrCAlwaysRate}{100.0\%}

\newcommand{\CrCAlwaysScore}{3.32}
\newcommand{\CrCAlwaysScoreStd}{0.79}
\newcommand{\CrCAlwaysWait}{255.8}

\newcommand{\CrCEpiPost}{2.35}

\newcommand{\CrCEpiPostRate}{15.8\%}

\newcommand{\CrCEpiRate}{26.2\%}

\newcommand{\CrCEpiScore}{2.13}

\newcommand{\CrCEpiWait}{68.6}

\newcommand{\CrCFrozenPost}{2.20}

\newcommand{\CrCFrozenPostRate}{18.4\%}

\newcommand{\CrCFrozenRate}{59.3\%}

\newcommand{\CrCFrozenScore}{2.37}

\newcommand{\CrCFrozenWait}{150.6}

\newcommand{\CrCGlobalPost}{3.65}

\newcommand{\CrCGlobalPostRate}{69.8\%}

\newcommand{\CrCGlobalRate}{70.1\%}

\newcommand{\CrCGlobalScore}{3.39}

\newcommand{\CrCGlobalWait}{177.6}

\newcommand{\CrCKnnPost}{3.65}

\newcommand{\CrCKnnPostRate}{77.9\%}

\newcommand{\CrCKnnRate}{75.8\%}

\newcommand{\CrCKnnScore}{3.00}

\newcommand{\CrCKnnWait}{196.7}

\newcommand{\CrCOursCallReduction}{46.0\%}

\newcommand{\CrCOursPost}{3.35}

\newcommand{\CrCOursPostRate}{46.7\%}

\newcommand{\CrCOursRate}{54.0\%}

\newcommand{\CrCOursScore}{2.62}
\newcommand{\CrCOursScoreStd}{0.78}
\newcommand{\CrCOursWait}{138.1}

\newcommand{\CrCTestCallsPholm}{0.0098}
\newcommand{\CrCTestEpiPholm}{0.0098}
\newcommand{\CrCTestFrozenPholm}{0.059}
\newcommand{\CrCTestFrozenPraw}{0.029}
\newcommand{\CrCTestGlobalPholm}{0.0098}
\newcommand{\CrContCalls}{19,785}
\newcommand{\CrContRuns}{70}

\newcommand{\CrDAlwaysPost}{0.97}

\newcommand{\CrDAlwaysPostRate}{100.0\%}

\newcommand{\CrDAlwaysRate}{100.0\%}

\newcommand{\CrDAlwaysScore}{2.06}
\newcommand{\CrDAlwaysScoreStd}{0.67}
\newcommand{\CrDAlwaysWait}{258.3}

\newcommand{\CrDGlobalPost}{0.38}

\newcommand{\CrDGlobalPostRate}{22.9\%}

\newcommand{\CrDGlobalRate}{46.2\%}

\newcommand{\CrDGlobalScore}{2.09}

\newcommand{\CrDGlobalWait}{121.0}

\newcommand{\CrDNoInflatePost}{0.25}

\newcommand{\CrDNoInflatePostRate}{15.2\%}

\newcommand{\CrDNoInflateRate}{35.6\%}

\newcommand{\CrDNoInflateScore}{1.86}

\newcommand{\CrDNoInflateWait}{92.0}

\newcommand{\CrDOursCallReduction}{59.3\%}

\newcommand{\CrDOursPost}{0.47}

\newcommand{\CrDOursPostRate}{21.7\%}
\newcommand{\CrDOursPostRetention}{48.7\%}

\newcommand{\CrDOursRate}{40.8\%}

\newcommand{\CrDOursScore}{1.96}
\newcommand{\CrDOursScoreRetention}{95.5\%}

\newcommand{\CrDOursWait}{107.1}

\newcommand{\CrDSymPost}{0.50}

\newcommand{\CrDSymPostRate}{18.2\%}

\newcommand{\CrDSymRate}{39.5\%}

\newcommand{\CrDSymScore}{1.77}

\newcommand{\CrDSymVsOursPraw}{1.000}
\newcommand{\CrDSymWait}{103.9}
\newcommand{\CrDTestCallsPholm}{0.012}
\newcommand{\CrDTestGlobalPholm}{0.039}

\newcommand{\CrDriftCalls}{45,398}
\newcommand{\CrDriftRuns}{230}
\newcommand{\CrEfIntrCalls}{268}
\newcommand{\CrEfIntrSent}{269}
\newcommand{\CrEfIntrWaitS}{1222}
\newcommand{\CrEfStageOneCalls}{6,603}

\newcommand{\CrEfStageTwoCalls}{13,379}

\newcommand{\CrNineAlwaysPost}{0.80}

\newcommand{\CrNineAlwaysRate}{100.0\%}

\newcommand{\CrNineCalls}{6,505}

\newcommand{\CrNineEpiPost}{0.25}

\newcommand{\CrNineEpiRate}{22.4\%}

\newcommand{\CrNineFailMemPost}{0.35}

\newcommand{\CrNineFailMemRate}{27.6\%}

\newcommand{\CrNineOursPost}{0.45}

\newcommand{\CrNineOursRate}{42.5\%}

\newcommand{\CrNineRuns}{30}

\newcommand{\CrNtInvalidTotal}{59}

\newcommand{\CrTAlwaysLift}{+2.15}
\newcommand{\CrTAlwaysLiftHi}{+2.65}
\newcommand{\CrTAlwaysLiftLo}{+1.67}
\newcommand{\CrTAlwaysLiftP}{0.0020}
\newcommand{\CrTAlwaysPost}{3.12}

\newcommand{\CrTAlwaysPostRate}{100.0\%}

\newcommand{\CrTAlwaysRate}{100.0\%}

\newcommand{\CrTAlwaysScore}{3.50}
\newcommand{\CrTAlwaysScoreStd}{1.10}
\newcommand{\CrTAlwaysWait}{2114.8}

\newcommand{\CrTFailHighPost}{1.85}

\newcommand{\CrTFailHighPostRate}{39.4\%}

\newcommand{\CrTFailHighPreRate}{92.5\%}
\newcommand{\CrTFailHighRate}{66.4\%}

\newcommand{\CrTFailHighScore}{3.14}

\newcommand{\CrTFailHighWait}{1298.3}

\newcommand{\CrTKnnHighPost}{2.92}

\newcommand{\CrTKnnHighPostRate}{76.2\%}

\newcommand{\CrTKnnHighRate}{78.5\%}

\newcommand{\CrTKnnHighScore}{2.90}

\newcommand{\CrTKnnHighWait}{1642.1}

\newcommand{\CrTMatchFailMemDiff}{+0.47}
\newcommand{\CrTMatchFailMemHi}{+1.21}
\newcommand{\CrTMatchFailMemLo}{-0.38}
\newcommand{\CrTMatchFailMemPholm}{0.301}
\newcommand{\CrTMatchFailMemPraw}{0.301}
\newcommand{\CrTMatchFailMemRelPct}{26.6\%}
\newcommand{\CrTMatchFailMemVal}{1.76}
\newcommand{\CrTMatchFailMemWins}{8}
\newcommand{\CrTMatchKnnDiff}{+0.48}
\newcommand{\CrTMatchKnnHi}{+0.97}
\newcommand{\CrTMatchKnnLo}{-0.005}
\newcommand{\CrTMatchKnnPholm}{0.211}
\newcommand{\CrTMatchKnnPraw}{0.105}
\newcommand{\CrTMatchKnnRelPct}{27.3\%}
\newcommand{\CrTMatchKnnVal}{1.75}
\newcommand{\CrTMatchKnnWins}{9}
\newcommand{\CrTMatchThriftyDiff}{+0.78}
\newcommand{\CrTMatchThriftyHi}{+1.43}
\newcommand{\CrTMatchThriftyLo}{+0.06}
\newcommand{\CrTMatchThriftyPholm}{0.211}
\newcommand{\CrTMatchThriftyPraw}{0.070}
\newcommand{\CrTMatchThriftyRelPct}{53.5\%}
\newcommand{\CrTMatchThriftyVal}{1.45}
\newcommand{\CrTMatchThriftyWins}{8}

\newcommand{\CrTOursCallReduction}{57.2\%}

\newcommand{\CrTOursLiftFactor}{4.68}
\newcommand{\CrTOursPost}{2.23}

\newcommand{\CrTOursPostRate}{33.9\%}

\newcommand{\CrTOursPreRate}{50.6\%}
\newcommand{\CrTOursRate}{42.4\%}

\newcommand{\CrTOursScore}{2.58}
\newcommand{\CrTOursScoreStd}{0.77}
\newcommand{\CrTOursVsAlwaysPraw}{0.041}
\newcommand{\CrTOursWait}{848.9}
\newcommand{\CrTOursWaitReduction}{59.9\%}

\newcommand{\CrTThriftyHighPost}{1.88}

\newcommand{\CrTThriftyHighPostRate}{31.8\%}

\newcommand{\CrTThriftyHighPreRate}{88.2\%}
\newcommand{\CrTThriftyHighRate}{60.0\%}

\newcommand{\CrTThriftyHighScore}{3.12}

\newcommand{\CrTThriftyHighWait}{1176.5}

\newcommand{\HpCrDim}{44}
\newcommand{\HpCrHidden}{48}
\newcommand{\HpCrLambda}{0.30}
\newcommand{\HpCrMaxNoProg}{3}
\newcommand{\HpCrMaxSameHabit}{6}
\newcommand{\HpCrMinDemos}{2}
\newcommand{\HpCrPruneFloor}{0.15}
\newcommand{\HpCrQuarantineFails}{2}
\newcommand{\HpCrReplayBatch}{20}
\newcommand{\HpCrReplayCap}{128}
\newcommand{\HpCrReplayDecay}{0.50}
\newcommand{\HpCrResetGain}{0.55}
\newcommand{\HpCrTauConf}{0.52}
\newcommand{\HpCrTauEpi}{0.68}
\newcommand{\HpCrTauMargin}{0.12}
\newcommand{\HpCrTauOk}{0.40}
\newcommand{\HpCrTauSurp}{0.78}
\newcommand{\HpCrTraceDecay}{0.75}
\newcommand{\HpCrTraceLen}{4}
\newcommand{\HpMgDim}{40}
\newcommand{\HpMgHidden}{32}
\newcommand{\HpMgLambda}{0.30}
\newcommand{\HpMgMaxNoProg}{3}
\newcommand{\HpMgMaxSameHabit}{8}
\newcommand{\HpMgMinDemos}{2}
\newcommand{\HpMgPruneFloor}{0.15}
\newcommand{\HpMgQuarantineFails}{2}
\newcommand{\HpMgReplayBatch}{20}
\newcommand{\HpMgReplayCap}{128}
\newcommand{\HpMgReplayDecay}{0.45}
\newcommand{\HpMgResetGain}{0.55}
\newcommand{\HpMgTauConf}{0.58}
\newcommand{\HpMgTauEpi}{0.66}
\newcommand{\HpMgTauMargin}{0.16}
\newcommand{\HpMgTauOk}{0.45}
\newcommand{\HpMgTauSurp}{0.72}
\newcommand{\HpMgTraceDecay}{0.80}
\newcommand{\HpMgTraceLen}{4}
\newcommand{\LatCrLocalMedMs}{0.05}
\newcommand{\LatCrLocalPnfiveMs}{0.11}
\newcommand{\LatCrSgdMedMs}{1.07}
\newcommand{\LatCrSgdPnfiveMs}{1.82}
\newcommand{\LatCrShiftMedMs}{0.94}
\newcommand{\LatCrShiftPnfiveMs}{1.60}
\newcommand{\LatMcLocalMedMs}{0.05}
\newcommand{\LatMcLocalPnfiveMs}{0.13}
\newcommand{\LatMcSgdMedMs}{1.11}
\newcommand{\LatMcSgdPnfiveMs}{2.06}
\newcommand{\LatMcShiftMedMs}{0.97}
\newcommand{\LatMcShiftPnfiveMs}{1.89}
\newcommand{\LatMgLocalMedMs}{0.03}
\newcommand{\LatMgLocalPnfiveMs}{0.06}
\newcommand{\LatMgSgdMedMs}{0.91}
\newcommand{\LatMgSgdPnfiveMs}{1.88}
\newcommand{\LatMgShiftMedMs}{0.85}
\newcommand{\LatMgShiftPnfiveMs}{1.29}
\newcommand{\McCalls}{1,714}

\newcommand{\McFullDeaths}{6.33}
\newcommand{\McFullDecCalls}{199.67}
\newcommand{\McFullEffCalls}{218.00}
\newcommand{\McFullExec}{938.9}
\newcommand{\McFullFurnaceCount}{2}
\newcommand{\McFullHits}{0.0}
\newcommand{\McFullMilestones}{5.67}
\newcommand{\McFullRepOneDeaths}{0}
\newcommand{\McFullRepOneDec}{200}
\newcommand{\McFullRepOneEff}{219}

\newcommand{\McFullRepOneMs}{6}
\newcommand{\McFullRepOneWait}{892.1}
\newcommand{\McFullRepThreeDeaths}{0}
\newcommand{\McFullRepThreeDec}{200}
\newcommand{\McFullRepThreeEff}{216}

\newcommand{\McFullRepThreeMs}{5}
\newcommand{\McFullRepThreeWait}{865.7}
\newcommand{\McFullRepTwoDeaths}{19}
\newcommand{\McFullRepTwoDec}{199}
\newcommand{\McFullRepTwoEff}{219}

\newcommand{\McFullRepTwoMs}{6}
\newcommand{\McFullRepTwoWait}{967.2}

\newcommand{\McFullWait}{908.3}
\newcommand{\McFullWallMin}{34.7}

\newcommand{\McOursDeaths}{5.67}
\newcommand{\McOursDecCalls}{160.33}
\newcommand{\McOursDecSavePct}{19.7\%}
\newcommand{\McOursEffCalls}{180.00}
\newcommand{\McOursEffSavePct}{17.4\%}
\newcommand{\McOursExec}{1357.7}
\newcommand{\McOursFurnaceCount}{3}
\newcommand{\McOursHits}{39.0}
\newcommand{\McOursMilestones}{5.67}
\newcommand{\McOursRepOneDeaths}{2}
\newcommand{\McOursRepOneDec}{151}
\newcommand{\McOursRepOneEff}{164}
\newcommand{\McOursRepOneHits}{49}
\newcommand{\McOursRepOneMs}{6}
\newcommand{\McOursRepOneWait}{708.2}
\newcommand{\McOursRepThreeDeaths}{6}
\newcommand{\McOursRepThreeDec}{174}
\newcommand{\McOursRepThreeEff}{195}
\newcommand{\McOursRepThreeHits}{26}
\newcommand{\McOursRepThreeMs}{5}
\newcommand{\McOursRepThreeWait}{887.3}
\newcommand{\McOursRepTwoDeaths}{9}
\newcommand{\McOursRepTwoDec}{156}
\newcommand{\McOursRepTwoEff}{181}
\newcommand{\McOursRepTwoHits}{42}
\newcommand{\McOursRepTwoMs}{6}
\newcommand{\McOursRepTwoWait}{806.2}

\newcommand{\McOursWait}{800.6}
\newcommand{\McOursWallMin}{39.8}

\newcommand{\McReactDeaths}{5.33}
\newcommand{\McReactDecCalls}{155.67}
\newcommand{\McReactEffCalls}{173.33}

\newcommand{\McReactExec}{971.2}
\newcommand{\McReactFurnaceCount}{1}
\newcommand{\McReactHits}{44.0}
\newcommand{\McReactMilestones}{5.67}
\newcommand{\McReactRepOneDeaths}{8}
\newcommand{\McReactRepOneDec}{153}
\newcommand{\McReactRepOneEff}{172}
\newcommand{\McReactRepOneHits}{46}
\newcommand{\McReactRepOneMs}{5}
\newcommand{\McReactRepOneWait}{719.5}
\newcommand{\McReactRepThreeDeaths}{8}
\newcommand{\McReactRepThreeDec}{158}
\newcommand{\McReactRepThreeEff}{178}
\newcommand{\McReactRepThreeHits}{42}
\newcommand{\McReactRepThreeMs}{6}
\newcommand{\McReactRepThreeWait}{746.0}
\newcommand{\McReactRepTwoDeaths}{0}
\newcommand{\McReactRepTwoDec}{156}
\newcommand{\McReactRepTwoEff}{170}
\newcommand{\McReactRepTwoHits}{44}
\newcommand{\McReactRepTwoMs}{6}
\newcommand{\McReactRepTwoWait}{639.4}

\newcommand{\McReactWait}{701.6}
\newcommand{\McReactWallMin}{30.9}
\newcommand{\McRuns}{9}
\newcommand{\MgAlwaysCalls}{230.0}
\newcommand{\MgAlwaysOverall}{87.3\%}
\newcommand{\MgAlwaysOverallStd}{4.7}
\newcommand{\MgAlwaysPDrift}{87.5\%}
\newcommand{\MgAlwaysPLava}{0.00}
\newcommand{\MgAlwaysPOrtho}{100.0\%}
\newcommand{\MgAlwaysPReturn}{100.0\%}
\newcommand{\MgAlwaysRate}{100.0\%}

\newcommand{\MgAlwaysWait}{103.5}

\newcommand{\MgDecayOnlyOverall}{66.7\%}
\newcommand{\MgDecayOnlyOverallStd}{14.0}
\newcommand{\MgDecayOnlyPDrift}{37.5\%}
\newcommand{\MgDecayOnlyPLava}{0.00}
\newcommand{\MgDecayOnlyPOrtho}{3.3\%}
\newcommand{\MgDecayOnlyPReturn}{3.4\%}
\newcommand{\MgDecayOnlyRate}{21.1\%}

\newcommand{\MgDecayOnlyWait}{22.6}

\newcommand{\MgEpiOverall}{56.0\%}
\newcommand{\MgEpiOverallStd}{10.8}
\newcommand{\MgEpiPDrift}{0.0\%}
\newcommand{\MgEpiPLava}{0.00}
\newcommand{\MgEpiPOrtho}{2.1\%}
\newcommand{\MgEpiPReturn}{3.5\%}
\newcommand{\MgEpiRate}{18.8\%}

\newcommand{\MgEpiWait}{18.1}
\newcommand{\MgEqGlobalInRange}{9}
\newcommand{\MgEqGlobalOrthoPraw}{0.0059}
\newcommand{\MgEqGlobalOrthoRate}{32.3\%}
\newcommand{\MgEqGlobalStrictOrthoRate}{29.5\%}
\newcommand{\MgEqGlobalStrictPraw}{0.012}
\newcommand{\MgEqKnnInRange}{10}
\newcommand{\MgEqThriftyInRange}{8}
\newcommand{\MgEqThriftyStrictDiffPP}{+44.2}
\newcommand{\MgEqThriftyStrictPraw}{0.0078}

\newcommand{\MgFailMemOverall}{71.0\%}
\newcommand{\MgFailMemOverallStd}{12.4}
\newcommand{\MgFailMemPDrift}{48.8\%}
\newcommand{\MgFailMemPLava}{0.00}
\newcommand{\MgFailMemPOrtho}{5.7\%}
\newcommand{\MgFailMemPReturn}{3.0\%}
\newcommand{\MgFailMemRate}{25.5\%}

\newcommand{\MgFailMemWait}{27.9}

\newcommand{\MgFrozenOverall}{49.3\%}
\newcommand{\MgFrozenOverallStd}{9.6}
\newcommand{\MgFrozenPDrift}{7.5\%}
\newcommand{\MgFrozenPLava}{3.40}
\newcommand{\MgFrozenPOrtho}{9.5\%}
\newcommand{\MgFrozenPReturn}{2.0\%}
\newcommand{\MgFrozenRate}{31.8\%}

\newcommand{\MgFrozenWait}{15.1}
\newcommand{\MgGammaCalls}{1,324}

\newcommand{\MgGammaHighOverall}{77.7\%}

\newcommand{\MgGammaHighPDrift}{72.5\%}

\newcommand{\MgGammaLowOverall}{77.3\%}

\newcommand{\MgGammaLowPDrift}{65.0\%}

\newcommand{\MgGammaRuns}{20}

\newcommand{\MgGlobalOverall}{81.0\%}
\newcommand{\MgGlobalOverallStd}{6.2}
\newcommand{\MgGlobalPDrift}{80.0\%}
\newcommand{\MgGlobalPLava}{0.00}
\newcommand{\MgGlobalPOrtho}{42.5\%}
\newcommand{\MgGlobalPOrthoSucc}{77.5\%}
\newcommand{\MgGlobalPReturn}{6.1\%}
\newcommand{\MgGlobalRate}{37.6\%}

\newcommand{\MgGlobalWait}{37.0}

\newcommand{\MgInflateOnlyOverall}{78.3\%}
\newcommand{\MgInflateOnlyOverallStd}{6.0}
\newcommand{\MgInflateOnlyPDrift}{68.8\%}
\newcommand{\MgInflateOnlyPLava}{0.00}
\newcommand{\MgInflateOnlyPOrtho}{18.9\%}
\newcommand{\MgInflateOnlyPReturn}{3.1\%}
\newcommand{\MgInflateOnlyRate}{31.3\%}

\newcommand{\MgInflateOnlyWait}{30.6}
\newcommand{\MgInflateVsOursPraw}{0.250}

\newcommand{\MgKnnValOverall}{75.3\%}

\newcommand{\MgKnnValPDrift}{67.5\%}
\newcommand{\MgKnnValPLava}{0.00}
\newcommand{\MgKnnValPOrtho}{28.4\%}
\newcommand{\MgKnnValPReturn}{24.5\%}
\newcommand{\MgKnnValRate}{36.0\%}

\newcommand{\MgKnnValWait}{39.2}

\newcommand{\MgNineAlwaysOverall}{80.3\%}
\newcommand{\MgNineAlwaysOverallStd}{7.5}
\newcommand{\MgNineAlwaysPDrift}{63.7\%}

\newcommand{\MgNineAlwaysPOrtho}{100.0\%}
\newcommand{\MgNineAlwaysPReturn}{100.0\%}
\newcommand{\MgNineAlwaysRate}{100.0\%}

\newcommand{\MgNineAlwaysWait}{122.0}
\newcommand{\MgNineCalls}{5,057}

\newcommand{\MgNineEpiOverall}{65.3\%}
\newcommand{\MgNineEpiOverallStd}{5.6}
\newcommand{\MgNineEpiPDrift}{0.0\%}

\newcommand{\MgNineEpiPOrtho}{13.7\%}
\newcommand{\MgNineEpiPReturn}{0.5\%}
\newcommand{\MgNineEpiRate}{27.1\%}

\newcommand{\MgNineEpiWait}{31.3}

\newcommand{\MgNineFailMemOverall}{72.0\%}
\newcommand{\MgNineFailMemOverallStd}{4.8}
\newcommand{\MgNineFailMemPDrift}{26.2\%}

\newcommand{\MgNineFailMemPOrtho}{11.9\%}
\newcommand{\MgNineFailMemPReturn}{0.5\%}
\newcommand{\MgNineFailMemRate}{37.0\%}

\newcommand{\MgNineFailMemWait}{43.5}

\newcommand{\MgNineGlobalOverall}{78.0\%}
\newcommand{\MgNineGlobalOverallStd}{8.2}
\newcommand{\MgNineGlobalPDrift}{55.0\%}

\newcommand{\MgNineGlobalPOrtho}{64.4\%}
\newcommand{\MgNineGlobalPReturn}{0.5\%}
\newcommand{\MgNineGlobalRate}{48.1\%}

\newcommand{\MgNineGlobalWait}{57.2}

\newcommand{\MgNineKnnOverall}{73.7\%}
\newcommand{\MgNineKnnOverallStd}{8.4}
\newcommand{\MgNineKnnPDrift}{30.0\%}

\newcommand{\MgNineKnnPOrtho}{35.0\%}
\newcommand{\MgNineKnnPReturn}{12.9\%}
\newcommand{\MgNineKnnRate}{33.1\%}

\newcommand{\MgNineKnnWait}{39.5}

\newcommand{\MgNineNoInflateOverall}{68.0\%}
\newcommand{\MgNineNoInflateOverallStd}{7.3}
\newcommand{\MgNineNoInflatePDrift}{12.5\%}

\newcommand{\MgNineNoInflatePOrtho}{13.2\%}
\newcommand{\MgNineNoInflatePReturn}{0.5\%}
\newcommand{\MgNineNoInflateRate}{33.5\%}

\newcommand{\MgNineNoInflateWait}{39.0}
\newcommand{\MgNineOursCallReduction}{61.1\%}

\newcommand{\MgNineOursOverall}{78.0\%}
\newcommand{\MgNineOursOverallStd}{7.2}
\newcommand{\MgNineOursPDrift}{50.0\%}

\newcommand{\MgNineOursPOrtho}{30.0\%}
\newcommand{\MgNineOursPReturn}{0.5\%}
\newcommand{\MgNineOursRate}{42.2\%}

\newcommand{\MgNineOursWait}{50.2}
\newcommand{\MgNineRuns}{80}
\newcommand{\MgNineTestDriftFailMemPholm}{0.014}
\newcommand{\MgNineTestOrthoGlobalPholm}{0.014}

\newcommand{\MgNineThriftyOverall}{65.3\%}
\newcommand{\MgNineThriftyOverallStd}{5.6}
\newcommand{\MgNineThriftyPDrift}{0.0\%}

\newcommand{\MgNineThriftyPOrtho}{13.3\%}
\newcommand{\MgNineThriftyPReturn}{0.5\%}
\newcommand{\MgNineThriftyRate}{29.6\%}

\newcommand{\MgNineThriftyWait}{32.5}

\newcommand{\MgNoInflateOverall}{67.0\%}
\newcommand{\MgNoInflateOverallStd}{12.6}
\newcommand{\MgNoInflatePDrift}{42.5\%}
\newcommand{\MgNoInflatePLava}{0.00}
\newcommand{\MgNoInflatePOrtho}{4.1\%}
\newcommand{\MgNoInflatePReturn}{2.9\%}
\newcommand{\MgNoInflateRate}{21.9\%}

\newcommand{\MgNoInflateWait}{22.9}
\newcommand{\MgOursCallReduction}{70.3\%}
\newcommand{\MgOursCalls}{68.2}
\newcommand{\MgOursOverall}{77.7\%}
\newcommand{\MgOursOverallStd}{7.5}
\newcommand{\MgOursPDrift}{72.5\%}
\newcommand{\MgOursPLava}{0.00}
\newcommand{\MgOursPOrtho}{15.0\%}
\newcommand{\MgOursPOrthoSucc}{67.5\%}
\newcommand{\MgOursPReturn}{3.4\%}
\newcommand{\MgOursRate}{31.0\%}

\newcommand{\MgOursVsAlwaysLossPP}{9.7}
\newcommand{\MgOursVsAlwaysPraw}{0.0020}
\newcommand{\MgOursWait}{31.2}
\newcommand{\MgOursWaitReduction}{69.9\%}

\newcommand{\MgPeriodicOverall}{72.3\%}
\newcommand{\MgPeriodicOverallStd}{9.3}
\newcommand{\MgPeriodicPDrift}{52.5\%}
\newcommand{\MgPeriodicPLava}{1.00}
\newcommand{\MgPeriodicPOrtho}{38.7\%}
\newcommand{\MgPeriodicPReturn}{36.8\%}
\newcommand{\MgPeriodicRate}{41.2\%}

\newcommand{\MgPeriodicWait}{40.9}

\newcommand{\MgRandomOverall}{70.0\%}
\newcommand{\MgRandomOverallStd}{4.2}
\newcommand{\MgRandomPDrift}{36.2\%}
\newcommand{\MgRandomPLava}{0.20}
\newcommand{\MgRandomPOrtho}{33.8\%}
\newcommand{\MgRandomPReturn}{33.0\%}
\newcommand{\MgRandomRate}{37.3\%}

\newcommand{\MgRandomWait}{39.5}

\newcommand{\MgReactOverall}{59.3\%}
\newcommand{\MgReactOverallStd}{15.3}
\newcommand{\MgReactPDrift}{35.0\%}
\newcommand{\MgReactPLava}{0.70}
\newcommand{\MgReactPOrtho}{1.9\%}
\newcommand{\MgReactPReturn}{2.9\%}
\newcommand{\MgReactRate}{8.3\%}

\newcommand{\MgReactWait}{11.7}

\newcommand{\MgTestCallsAlwaysPholm}{0.014}

\newcommand{\MgTestDriftEpiPholm}{0.014}

\newcommand{\MgTestDriftFailMemPholm}{0.014}

\newcommand{\MgTestEqDriftKnnMeanB}{60.8\%}
\newcommand{\MgTestEqDriftKnnPholm}{0.039}

\newcommand{\MgTestEqDriftThriftyMeanB}{24.6\%}
\newcommand{\MgTestEqDriftThriftyPholm}{0.014}

\newcommand{\MgTestEqOvKnnDiffPP}{+7.9}
\newcommand{\MgTestEqOvKnnMeanB}{69.8\%}
\newcommand{\MgTestEqOvKnnPholm}{0.014}

\newcommand{\MgTestOrthoGlobalPholm}{0.014}

\newcommand{\MgThreeFiveCalls}{24,048}
\newcommand{\MgThreeFiveRuns}{350}

\newcommand{\MgThriftyOverall}{65.3\%}

\newcommand{\MgThriftyPDrift}{28.7\%}
\newcommand{\MgThriftyPLava}{0.00}
\newcommand{\MgThriftyPOrtho}{5.4\%}
\newcommand{\MgThriftyPReturn}{3.5\%}
\newcommand{\MgThriftyRate}{20.9\%}

\newcommand{\MgThriftyWait}{21.8}

\newcommand{\OvGlobalFiveRate}{100.0\%}
\newcommand{\OvGlobalNineRate}{70.7\%}
\newcommand{\OvGlobalSevenRate}{98.0\%}
\newcommand{\OvGlobalThreeRate}{100.0\%}

\newcommand{\OvRankOneFiveRate}{15.4\%}
\newcommand{\OvRankOneNineRate}{9.7\%}
\newcommand{\OvRankOneSevenRate}{24.3\%}

\newcommand{\OvRankOneZeroRate}{0.0\%}

\newcommand{\ScBiasRankOneSixtyFourCollat}{62.0}

\newcommand{\ScGlobalEightCollat}{28.2}

\newcommand{\ScGlobalSixtyFourCollat}{310.0}

\newcommand{\ScRankOneEightCollat}{0.0}

\newcommand{\ScRankOneSixtyFourCollat}{0.0}

\newcommand{\ScTheoremOneTotalRuns}{600}
\newcommand{\ScTheoremOneViolations}{0}
\newcommand{\SensGridOneAHighHighPost}{99.49\%}
\newcommand{\SensGridOneAHighHighRate}{5.7\%}
\newcommand{\SensGridOneAHighLowPost}{99.48\%}
\newcommand{\SensGridOneAHighLowRate}{5.7\%}
\newcommand{\SensGridOneAHighMidPost}{99.49\%}
\newcommand{\SensGridOneAHighMidRate}{5.7\%}
\newcommand{\SensGridOneALowHighPost}{99.46\%}
\newcommand{\SensGridOneALowHighRate}{5.7\%}
\newcommand{\SensGridOneALowLowPost}{99.44\%}
\newcommand{\SensGridOneALowLowRate}{5.8\%}
\newcommand{\SensGridOneALowMidPost}{99.45\%}
\newcommand{\SensGridOneALowMidRate}{5.7\%}
\newcommand{\SensGridOneAMidHighPost}{99.48\%}
\newcommand{\SensGridOneAMidHighRate}{5.6\%}
\newcommand{\SensGridOneAMidLowPost}{99.46\%}
\newcommand{\SensGridOneAMidLowRate}{5.7\%}
\newcommand{\SensGridOneAMidMidPost}{99.47\%}
\newcommand{\SensGridOneAMidMidRate}{5.7\%}
\newcommand{\SensGridOneBHighHighPost}{98.52\%}
\newcommand{\SensGridOneBHighHighRate}{8.8\%}
\newcommand{\SensGridOneBHighLowPost}{99.11\%}
\newcommand{\SensGridOneBHighLowRate}{6.3\%}
\newcommand{\SensGridOneBHighMidPost}{98.74\%}
\newcommand{\SensGridOneBHighMidRate}{6.9\%}
\newcommand{\SensGridOneBLowHighPost}{98.29\%}
\newcommand{\SensGridOneBLowHighRate}{8.5\%}
\newcommand{\SensGridOneBLowLowPost}{99.14\%}
\newcommand{\SensGridOneBLowLowRate}{5.9\%}
\newcommand{\SensGridOneBLowMidPost}{98.81\%}
\newcommand{\SensGridOneBLowMidRate}{6.3\%}
\newcommand{\SensGridOneBMidHighPost}{98.48\%}
\newcommand{\SensGridOneBMidHighRate}{8.7\%}
\newcommand{\SensGridOneBMidLowPost}{99.07\%}
\newcommand{\SensGridOneBMidLowRate}{6.1\%}
\newcommand{\SensGridOneBMidMidPost}{98.73\%}
\newcommand{\SensGridOneBMidMidRate}{6.7\%}
\newcommand{\SensOneAPostMax}{99.49\%}
\newcommand{\SensOneAPostMin}{99.45\%}

\newcommand{\SensOneBEpiPost}{3.8\%}
\newcommand{\SensOneBPostMax}{98.81\%}
\newcommand{\SensOneBPostMin}{98.73\%}
\newcommand{\SensTauSurpMax}{98.74\%}
\newcommand{\SensTauSurpMin}{98.73\%}
\newcommand{\SuAAlwaysAcc}{95.9\%}
\newcommand{\SuAAlwaysHaz}{16.8}

\newcommand{\SuAAlwaysRate}{100.0\%}
\newcommand{\SuAEpiAcc}{92.0\%}
\newcommand{\SuAEpiHaz}{63.4}

\newcommand{\SuAEpiRate}{4.7\%}
\newcommand{\SuAFailMemAcc}{99.4\%}
\newcommand{\SuAFailMemHaz}{4.4}

\newcommand{\SuAFailMemRate}{5.4\%}
\newcommand{\SuAFrozenAcc}{72.2\%}
\newcommand{\SuAFrozenHaz}{212.2}

\newcommand{\SuAFrozenRate}{55.8\%}
\newcommand{\SuAGlobalAcc}{99.6\%}
\newcommand{\SuAGlobalHaz}{2.6}

\newcommand{\SuAGlobalRate}{5.9\%}
\newcommand{\SuANoInflateAcc}{99.2\%}
\newcommand{\SuANoInflateHaz}{5.6}

\newcommand{\SuANoInflateRate}{5.4\%}
\newcommand{\SuAOursAcc}{99.6\%}
\newcommand{\SuAOursHaz}{2.9}

\newcommand{\SuAOursRate}{5.7\%}
\newcommand{\SuAReactAcc}{99.0\%}
\newcommand{\SuAReactHaz}{6.0}

\newcommand{\SuAReactRate}{2.4\%}

\newcommand{\SuBAlwaysHaz}{15.5}
\newcommand{\SuBAlwaysPost}{96.1\%}
\newcommand{\SuBAlwaysRate}{100.0\%}

\newcommand{\SuBEpiHaz}{385.0}
\newcommand{\SuBEpiPost}{3.8\%}
\newcommand{\SuBEpiRate}{3.0\%}

\newcommand{\SuBFailMemHaz}{16.5}
\newcommand{\SuBFailMemPost}{95.9\%}
\newcommand{\SuBFailMemRate}{12.1\%}

\newcommand{\SuBFrozenHaz}{400.0}
\newcommand{\SuBFrozenPost}{0.0\%}
\newcommand{\SuBFrozenRate}{50.0\%}

\newcommand{\SuBGlobalHaz}{3.1}
\newcommand{\SuBGlobalPost}{99.2\%}
\newcommand{\SuBGlobalRate}{6.3\%}

\newcommand{\SuBNoInflateHaz}{18.8}
\newcommand{\SuBNoInflatePost}{95.3\%}
\newcommand{\SuBNoInflateRate}{11.9\%}

\newcommand{\SuBOursHaz}{5.1}
\newcommand{\SuBOursPost}{98.7\%}
\newcommand{\SuBOursRate}{6.7\%}

\newcommand{\SuBReactHaz}{11.2}
\newcommand{\SuBReactPost}{97.2\%}
\newcommand{\SuBReactRate}{3.3\%}
\newcommand{\TotalAllCalls}{124,140}
\newcommand{\TotalAllHours}{42.8}
\newcommand{\TotalLiveCalls}{123,872}
\newcommand{\TotalLiveHours}{42.5}
\newcommand{\TotalLiveRuns}{870}

\newcommand{\XorTwentyTwoAlways}{78.4\%}
\newcommand{\XorTwentyTwoCallRate}{10.6\%}
\newcommand{\XorTwentyTwoCorFilt}{80.6\%}
\newcommand{\XorTwentyTwoCorFiltRate}{46.2\%}
\newcommand{\XorTwentyTwoCorUnfilt}{80.5\%}
\newcommand{\XorTwentyTwoCorUnfiltRate}{50.3\%}
\newcommand{\XorTwentyTwoIidFilt}{100.0\%}
\newcommand{\XorTwentyTwoIidUnfilt}{96.4\%}
\newcommand{\XorTwentyTwoIidUnfiltRate}{24.8\%}

\newcommand{\XorZeroCallRate}{7.4\%}

\newcommand{\XorZeroIidFilt}{100.0\%}

\newtheorem{theorem}{Theorem}
\newtheorem{proposition}{Proposition}

\icmltitlerunning{Online Habit Compilation with Sublinear Epistemic Wakeups under Non-Stationary Dynamics}

\begin{document}

\twocolumn[
\icmltitle{Online Habit Compilation with Sublinear Epistemic Wakeups\\under Non-Stationary Dynamics}

\begin{icmlauthorlist}
\icmlauthor{Shiqi Cao}{cityu}
\end{icmlauthorlist}

\icmlaffiliation{cityu}{City University of Hong Kong, Hong Kong SAR}
\icmlkeywords{Embodied Agents, Continual Learning, Fast-Slow Decision Making, Online Habit Compilation, Elliptical Potential, Directional Covariance Inflation}
\vskip 0.3in
]

\printAffiliationsAndNotice{}

\begin{abstract}
Querying a large language model (LLM) at every embodied step incurs multi-second latency and linear token cost on repetitive routines, while frozen fast policies or single-signal deferral gates fail under unseen hazards or silent reward reversals. We present \texttt{HabitController}, a zero-pretraining online CPU habit compiler (\LatMgLocalMedMs{}--\LatMcLocalMedMs{}\,ms median local step; \LatMgSgdMedMs{}--\LatMcSgdMedMs{}\,ms with rehearsal). It pairs Sherman-Morrison epistemic gating and an expanding 2-layer \texttt{tanh} MLP with an asymmetric outcome-shortfall predictor that triggers directional rank-1 eligibility-trace covariance inflation and localized replay decay on unexpected outcomes or hazards. Under covariance updates on completed wakeups, we give worst-case failure bounds for pure state-novelty and pure post-hoc gates (Proposition~\ref{prop:separation}) and separate i.i.d.\ slip denoising from deterministic bias ceilings (Proposition~\ref{prop:denoise}). Directional rank-1 inflation bounds epistemic-exceedance wakeups $N_{\text{epi}}(T)$ by $[d\log(1+T/(d\lambda))+ML\log(1+T/\lambda)]/\log(1+\tau_{\text{epi}}^2)$, which is $o(T)$ when $(d+ML)\log T=o(T)$, whereas isotropic resets force $\Omega(Md)$ orthogonal re-wakeups (Theorem~\ref{thm:sublinear}); periodic stagnation caps remain $\Theta(T)$. Across \TotalLiveRuns{} live-LM runs (\TotalLiveCalls{} calls) on \texttt{qwen4-35b-a3b} and \texttt{qwen3.5-9b}, \texttt{HabitController} on 10-seed MiniGrid (35B) cuts calls by \MgOursCallReduction{} (trading \MgOursVsAlwaysLossPP{}\,pp overall success vs.\ \texttt{Always-LLM}). It raises hidden pad-reversal success from \MgEpiPDrift{} to \MgOursPDrift{} ($p_{\text{Holm}}=\MgTestDriftEpiPholm$) over \texttt{ThriftyDAgger}-style, \texttt{Epi+FailMem}, and \texttt{kNN Cache}, and lowers P5 return calls from \MgGlobalPOrtho{} (\texttt{Dual-Global}) to \MgOursPOrtho{}. Under slow-thinking Crafter drift, it cuts LM wait by \CrTOursWaitReduction{} and leads equal-rate baselines in mean post-drift achievements on 8--9/10 seeds ($p_{\text{Holm}}\ge\CrTMatchThriftyPholm{}$).
\end{abstract}

\section{Introduction}
\label{sec:intro}

Interactive agents built on large language models (LLMs) can plan across open-ended tasks and invoke domain tools without task-specific training \citep{yao2023react,wang2023voyager,wang2023deps}. Running a full LLM on every environment step, however, spends $\Theta(T)$ model queries on repetitive navigation and survival actions. When the teacher uses test-time thinking tokens, each step adds several seconds of idle wait even after the underlying routine has been solved dozens of times.

Prior fast-slow and deferral designs struggle when deployed in non-stationary environments for three concrete reasons:
\begin{enumerate}
\item \emph{Static fast policies go stale after silent shifts.} Dual-process agents such as \textsc{SwiftSage} \citep{lin2023swiftsage}, \textsc{AnyS1} \citep{li2026anys1}, and \textsc{Program Distillation} \citep{zheng2026progdistill} fit or compile a fast policy offline. Skill libraries and trace caches such as \textsc{Voyager} \citep{wang2023voyager}, \textsc{Habits} \citep{weber2026habits}, \textsc{SkillCache} \citep{ni2026skillcache}, and \textsc{AgenticCache} \citep{kim2026agenticcache} replay stored programs or cached action sequences. When reward assignments or transition rules change without altering surface observations, pre-compiled routines keep executing outdated actions until re-verified.
\item \emph{Pure proactive and pure reactive triggers fail on opposite regimes.} Proactive state-novelty or token-uncertainty gates \citep{piatrashyn2026redact,sekhari2023selective} saturate once a state distribution becomes familiar, missing \emph{hidden concept drift} where only rewards or dynamics flip. Purely reactive monitors, including multi-signal triggers that watch visual change, progress, repetition, and failure \citep{jiang2026spike,cheng2026adarep}, intervene only after an action executes and therefore take first-entry losses in unseen lethal states.
\item \emph{Isotropic covariance resets trigger $\Omega(Md)$ collateral queries.} Resetting epistemic covariance globally ($P \leftarrow (1-\gamma)P + \gamma\lambda^{-1}I_d$) upon outcome surprise restores plasticity after hidden drift, but raises uncertainty along all $d$ feature directions at once. Familiar habits in unrelated subspaces must then re-query the teacher from scratch.
\end{enumerate}

We ask a direct operational question: \emph{when base LM weights are frozen and no offline trajectories are available, when should an agent wake its slow teacher, and how can it invalidate broken habits without wiping out unrelated ones?} To address this, we build \texttt{HabitController}, an online CPU habit compiler that starts from an empty store and couples proactive epistemic gating with directional rank-1 surprise inflation. Specifically:
\begin{itemize}
\item Proposition~\ref{prop:separation} gives worst-case constructions where pure state-novelty gates suffer $\Omega(T)$ hidden-drift regret and pure post-hoc triggers suffer $\Omega(K)$ first-entry hazards. Under Sherman-Morrison updates on completed wakeups, Theorem~\ref{thm:sublinear} bounds epistemic-exceedance wakeups $N_{\text{epi}}(T)$ by $[d\log(1 + T/(d\lambda)) + ML\log(1 + T/\lambda)]/\log(1 + \tau_{\text{epi}}^2)$, which grows sublinearly in $T$ whenever $(d+ML)\log T = o(T)$, whereas isotropic resets force $\Omega(Md)$ orthogonal re-wakeups. We separate $N_{\text{epi}}(T)$ from total calls $N_{\text{LLM}}(T)$, which remain $\Theta(T)$ when periodic stagnation caps are enabled, and formalize i.i.d.\ slip denoising versus correlated-bias limits in Proposition~\ref{prop:denoise}.
\item \texttt{HabitController} combines $O(d^2)$ Sherman-Morrison epistemic gating over completed wakeups with an online expanding 2-layer \texttt{tanh} MLP, a 128-slot ring replay buffer, multi-demo promotion, failure quarantine, and class-count-scaled pairwise dominance. An online linear outcome predictor computes asymmetric dynamics-shortfall surprise and drives sequential rank-1 eligibility-trace covariance inflation alongside time-weighted subspace replay decay, running in \LatMgLocalMedMs{}--\LatMcLocalMedMs{}\,ms median per local CPU hit step.
\item Across \TotalLiveRuns{} completed live-LM runs (\TotalLiveCalls{} effective calls, \TotalLiveHours{}\,h local inference) on \texttt{qwen4-35b-a3b} and \texttt{qwen3.5-9b}, we compare cost-performance frontiers against \texttt{kNN Action Cache}, \texttt{ThriftyDAgger}-style gating, \texttt{Epi+FailMem}, \texttt{SPIKE}-style reactive triggers, \texttt{Dual-Global}, and mechanism ablations via exact paired sign-flip tests with Holm correction. On 10-seed MiniGrid (35B), all 7 pre-specified primary tests pass. \texttt{HabitController} cuts calls by \MgOursCallReduction{} ($p_{\text{Holm}}=\MgTestCallsAlwaysPholm$) with \MgOursPLava{} P2 lava deaths while trading \MgOursVsAlwaysLossPP{}\,pp overall success relative to \texttt{Always-LLM} (\MgOursOverall{} vs.\ \MgAlwaysOverall{}). It raises P4 hidden pad-reversal success from \MgEpiPDrift{} (\texttt{State-Novelty Only}) to \MgOursPDrift{}, outperforming \texttt{ThriftyDAgger}-style, \texttt{Epi+FailMem}, and \texttt{kNN Cache}, and cuts P5 return calls from \MgGlobalPOrtho{} (\texttt{Dual-Global}) to \MgOursPOrtho{} ($p_{\text{Holm}}=\MgTestOrthoGlobalPholm$). Ablations on both 35B and 9B trace this recovery primarily to rank-1 covariance inflation.
\item On 10-seed Crafter continual survival (35B), \texttt{HabitController} cuts calls by \CrCOursCallReduction{} ($p_{\text{Holm}}=\CrCTestCallsPholm$) and exceeds \texttt{State-Novelty Only} by $+1.00$ late-stage achievements ($p_{\text{Holm}}=\CrCTestEpiPholm$). Under non-thinking axis-inversion drift, \texttt{Always-LLM} drops to \CrDAlwaysPost{} post-drift achievements, exposing a teacher adaptation ceiling that compresses all methods to 0.38--0.53. Turning on native test-time thinking raises \texttt{Always-LLM} to \CrTAlwaysPost{} ($p=\CrTAlwaysLiftP$) and lifts \texttt{HabitController} \CrTOursLiftFactor{}$\times$ to \CrTOursPost{} at \CrTOursRate{} calls. This saves \CrTOursWaitReduction{} of LM wait (trading $0.90$ achievements vs.\ \texttt{Always-LLM}, $p=\CrTOursVsAlwaysPraw{}$) and yields higher mean post-drift achievements than all three equal-rate baselines on 8--9/10 seeds ($p_{\text{Holm}}\in[\CrTMatchThriftyPholm{}, \CrTMatchFailMemPholm{}]$, below significance at $n=10$). Controlled 30/50-seed CPU suites verify paired $\Omega(Md)$ scaling, overlap spillover, $2\times 2$ XOR denoising, and hyperparameter stability, and Appendix~\ref{app:minecraft} reports a descriptive $3\times 3\times 200$ 3D Minecraft check.
\end{itemize}

\section{Related Work}
\label{sec:related}

\begin{table*}[t]
\centering
\caption{Comparison of fast-slow and deferral frameworks ($M$ drift resets, feature dim.\ $d$, trace len.\ $L$). Bound applies to $N_{\text{epi}}(T)$.}
\label{tab:comparison}
\scriptsize
\setlength{\tabcolsep}{2.1pt}
\begin{tabular}{@{}lcccccc@{}}
\toprule
Method / Paradigm & Zero-PT & 0-Tok Step & Proactive Gate & Hidden-Drift Action & Unchanged Calls & Bound on $N_{\text{epi}}(T)$ \\
\midrule
ReAct / Reflexion \citep{yao2023react,shinn2023reflexion} & Yes & No & N/A & Per-step LLM & N/A (100\% LLM) & $\Theta(T)$ total \\
Voyager \citep{wang2023voyager} & Yes & Code skill & Skill-level & Failure re-prompt & Skill-dep. & Task-dep. \\
SwiftSage / AnyS1 \citep{lin2023swiftsage,li2026anys1} & No & Partial (SLM) & Confidence & Fallback to S2 & N/A & $\Theta(T_{\text{OOD}})$ \\
Habits / SkillCache / AgenticCache & Online & Script/Cache & Guard/Sim. & Async/Trace re-val. & Key-local & Cache-dep. \\
ReDAct / FrugalGPT \citep{piatrashyn2026redact,chen2024frugalgpt} & SLM & No (SLM) & Token unc. & Partial unc.\ shift & N/A & $\Theta(T)$ SLM \\
ThriftyDAgger \citep{hoque2021thriftydagger} & Online IL & Yes & Nov.+Risk & Risk predictor only & Low & Saturates \\
SPIKE / AdaReP \citep{jiang2026spike,cheng2026adarep} & Yes & Yes & Reactive & Event/mismatch & Low & $\Omega(K)$ 1st-hit \\
Dual-Global (D-LinUCB / Restart) & Yes & Yes & Epistemic & Isotropic reset & High ($\Omega(Md)$) & $O((1+M)d\log T)$ \\
\textbf{\texttt{HabitController} (Ours)} & \textbf{Yes} & \textbf{Yes ($0.05$\,ms)} & \textbf{Epi.+Risk} & \textbf{Rank-1 trace infl.} & \textbf{0 if $\rho=0$} & \textbf{$O((d+ML)\log T)$} \\
\bottomrule
\end{tabular}
\end{table*}

\paragraph{Dual-Process Agents and Skill/Plan Caching.}
Several agent architectures reduce LLM query frequency through offline-distilled policies, code libraries, or plan caches. \textsc{SwiftSage} \citep{lin2023swiftsage} pairs a fine-tuned small LM with a slow planner, \textsc{AnyS1} \citep{li2026anys1} trains an offline 4B System-1 across workflow decision points, \textsc{Program Distillation} \citep{zheng2026progdistill} compiles reasoning traces into offline CPU code, and \textsc{CogRouter} \citep{yang2026cogrouter} learns step-level cognitive-depth routing. Skill and trace caches such as \textsc{Voyager} \citep{wang2023voyager}, \textsc{Habits} \citep{weber2026habits}, \textsc{SkillCache} \citep{ni2026skillcache}, and \textsc{AgenticCache} \citep{kim2026agenticcache} store executable scripts or asynchronous action plans. Related work evolves prompts for small LMs in \textsc{PACE} \citep{ling2026pace} or stores verbal reflections in System-2 memory in \textsc{Reflexion} and \textsc{ExpeL} \citep{shinn2023reflexion,zhao2024expel}. Rather than relying on offline training or static script lookup, \texttt{HabitController} trains a step-level neural policy online from scratch and ties outcome surprise directly to directional covariance resets.

\paragraph{Selective Deferral, Interactive Imitation, and Event Triggers.}
Learning-to-defer \citep{mozannar2020defer}, \textsc{FrugalGPT} \citep{chen2024frugalgpt}, and \textsc{ReDAct} \citep{piatrashyn2026redact} escalate uncertain steps from small models to larger LMs, while \textsc{When2Ask} \citep{hu2023when2ask} learns an RL query policy. Interactive imitation algorithms including \textsc{SafeDAgger} \citep{zhang2017safedagger}, \textsc{EnsembleDAgger} \citep{menda2019ensembledagger}, \textsc{LazyDAgger} \citep{hoque2021lazydagger}, \textsc{ThriftyDAgger} \citep{hoque2021thriftydagger}, and selective online regression \citep{sekhari2023selective} request demonstrations using novelty and risk predictors, but do not reopen saturated state uncertainty when hidden reward drift occurs. Reactive dual controllers such as \textsc{SPIKE} \citep{jiang2026spike} (monitoring visual change, progress, repetition, and failure) and \textsc{AdaReP} \citep{cheng2026adarep} re-plan after observed anomalies, leaving unseen first-entry hazards unguarded unless combined with a proactive novelty gate (Table~\ref{tab:comparison}).

\paragraph{Non-Stationary Bandits and Directional Forgetting.}
Non-stationary linear bandits adapt to drift through sliding windows \citep{cheung2019nonstationary}, exponential discounting in \textsc{D-LinUCB} \citep{russac2019dlinucb}, periodic restarts \citep{zhao2020restart}, or change-point resets \citep{liu2018cusum}. Because these resets inflate covariance isotropically across $\mathbb{R}^d$, they force $\Omega(Md)$ re-exploration along unchanged directions. In adaptive control, recursive least-squares estimators avoid windup through \emph{directional forgetting} along active excitation subspaces \citep{kulhavy1987restricted,cao2000directional}. We bring this principle to online habit compilation by inflating inverse covariance only along recent local eligibility traces when outcome shortfall occurs, paired with subspace-weighted replay decay.

\section{Method and Theoretical Analysis}
\label{sec:method}

\subsection{Problem Setup and Worst-Case Single-Signal Separation}

Consider a continual interaction stream $t = 1, \dots, T$ over bounded normalized state features $\phi_t \in \mathbb{R}^d$ ($\|\phi_t\|_2 \le 1$) and a discrete action/skill set $\mathcal{A}_t$ of size $K_t$. At step $t$, a CPU controller either executes a local habit $a_t \in \mathcal{A}_t$ at zero token cost ($w_t = 0$) or wakes the System-2 LLM ($w_t = 1$) at cost $c_{\text{LLM}} \gg c_{\text{local}}$. Executing $a_t$ yields a bounded outcome vector $y_t \in \mathbb{R}^m$, where $y_{t,0} \in \{0,1\}$ indicates immediate execution validity, accompanied by binary flags for task progress and environmental hazard.

\begin{proposition}[Worst-Case Separation of Pure Single-Signal Gates]
\label{prop:separation}
There exist continual environments over $\|\phi_t\|_2 \le 1$ such that:
\begin{enumerate}
\item \textbf{Hidden-Drift Regret of Pure State-Visitation Gates.} Suppose $w_t = \mathbb{I}[\sigma_{\text{epi}}(\phi_t) > \tau_{\text{epi}}]$ depends solely on $\{\phi_s\}_{s<t}$ and the local policy remains fixed whenever $w_t = 0$. Under a uniform stationary feature distribution $P(\phi)$ where the optimal action flips at $t_0 = \lfloor T/2 \rfloor$ on a subset of probability mass $p_0 > 0$ with per-step mistake loss $\ge c > 0$, for any fixed $\tau_{\text{epi}} > 0$ and large $T$, the gate wakes $0$ times after saturation and incurs $\Omega(T)$ post-drift regret.
\item \textbf{First-Entry Hazard Cost of Pure Post-Hoc Triggers.} Suppose $w_t$ depends only on post-hoc anomaly events observed up to step $t-1$, and defaults to an incumbent local habit when no anomaly has occurred. Across $K$ sequential entries into disjoint unseen feature regions where the incumbent habit immediately triggers a hazard on step 1, any pure post-hoc rule incurs at least $K = \Omega(K)$ hazards.
\end{enumerate}
\end{proposition}

\noindent Proof in Appendix~\ref{app:proofs}. Proposition~\ref{prop:separation} motivates pairing proactive state-novelty gating with post-hoc outcome-surprise resets.

\subsection{\texorpdfstring{\texttt{HabitController}}{HabitController} Architecture}

Let $\mathcal{W} \subseteq \{1, \dots, T\}$ denote completed System-2 wakeup steps. To gate unfamiliar states proactively, we maintain the inverse information matrix $P_t = \Sigma_t^{-1}$ initialized at $P_0 = \lambda^{-1}I_d$ ($\lambda > 0$) and evaluate epistemic uncertainty $\sigma_{\text{epi}}(\phi_t) = \sqrt{\phi_t^\top P_{t-1}\phi_t}$ before acting at step $t$. Whenever a wakeup completes ($t \in \mathcal{W}$), $P_t$ updates unconditionally via Sherman-Morrison in $O(d^2)$ time, even if the teacher's proposed action fails physical filtering. Zero-token local steps leave $P_t = P_{t-1}$ unless a surprise reset fires:
\[
P_t = P_{t-1} - \frac{P_{t-1}\phi_t \phi_t^\top P_{t-1}}{1 + \phi_t^\top P_{t-1}\phi_t} \quad (t \in \mathcal{W}).
\]

Local actions are parameterized by a 2-layer CPU MLP ($d \to h \to K_t$ with hidden activation $\tanh(W_1^\top \phi_t + b_1)$ and dynamically appended output heads) that predicts softmax probabilities $p(a \mid \phi_t)$ over non-quarantined valid habits. Only physically verified teacher demonstrations ($y_{t,0}=1$, positive step progress, and no hazard) enter the compiler. A newly seen action is promoted after $m_{\text{prom}}$ verified demonstrations, appended to a fixed-capacity FIFO ring replay buffer ($B=128$), and trained with 12 vectorized label-smoothed SGD updates over the fresh sample plus a strided minibatch of size $B_{\text{batch}}=20$. As the active habit count $K_t^{\text{act}}$ grows, raw softmax probabilities dilute across classes. Local execution therefore requires both a class-scaled confidence floor $p_{(1)} \ge \tilde{\tau}_{\text{conf}}(K_t^{\text{act}})$, defined as $\tau_{\text{conf}}$ for $K \le 2$ and $\min(\tau_{\text{conf}}, \max(0.28, 2.5/K))$ for $K > 2$, and scale-invariant pairwise dominance $p_{(1)}/(p_{(1)}+p_{(2)}) \ge \max(0.66, 0.5 + \tau_{\text{margin}})$ whenever $K_t^{\text{act}} > 1$. Failed local executions suppress the offending habit's logit for 2 steps and quarantine it after $q_{\text{fail}}$ consecutive local failures until a fresh verified demonstration clears it. Two liveness safeguards also wake the teacher immediately after a failure or hazard, or upon stagnation ($n_{\text{noprog}}$ consecutive no-progress steps or $n_{\text{same}}$ consecutive uses of one habit).

Alongside the policy, each habit $a$ maintains an online linear outcome predictor $\hat{y}_t = V_a \phi_t$ updated via LMS ($V_a \leftarrow V_a + \eta_{\text{out}}(y_t - \hat{y}_t)\phi_t^\top$), which blocks risky local execution when $\hat{y}_{t,0} < \tau_{\text{ok}}$. To prevent unexpected bonus rewards from triggering false drift alarms, we measure \emph{asymmetric dynamics-shortfall surprise}:
\[
s_t = \sqrt{\sum_{j \in \mathcal{B}^+} \max(0,\, \hat{y}_{t,j} - y_{t,j})^2 + \sum_{j \notin \mathcal{B}^+} (y_{t,j} - \hat{y}_{t,j})^2},
\]
where $\mathcal{B}^+$ indexes positive bonus-reward channels.

To localize plasticity after drift, a ring buffer $\mathcal{E}_t = \{\phi_{t_0}, \phi_{t_1}, \dots, \phi_{t_{L'-1}}\}$ ($L' \le L$, $t_0 = t$) records the most recent local-execution features, with unit directions $u_j = \phi_{t_j}/\|\phi_{t_j}\|_2$ and decaying trace weights $\eta_j = \gamma_{\text{tr}}^j$ ($j = 0, \dots, L'-1$). Whenever a local step triggers high surprise ($s_t > \tau_{\text{surp}}$) or an environmental hazard, we leave orthogonal directions untouched rather than resetting $P$ isotropically. For $j = 0, \dots, L'-1$ sequentially, we raise directional variance toward $\eta_j \gamma_{\text{reset}}\lambda^{-1}$:
\begin{equation}
\label{eq:rank1}
P \leftarrow P + \alpha_j u_j u_j^\top, \quad \alpha_j = \max\!\big(0,\, \eta_j \gamma_{\text{reset}}\lambda^{-1} - u_j^\top P u_j\big),
\end{equation}
and set a one-step surprise-wakeup flag. Any feature $\phi$ orthogonal to the trace ($\phi^\top u_j = 0$) retains its exact variance $\phi^\top P \phi$. At the same reset event, replay samples $(\phi_i, a_i, \omega_i) \in \mathcal{R}$ undergo \emph{time-weighted subspace replay decay}:
\begin{equation}
\label{eq:replay_decay}
\omega_i \leftarrow \omega_i \cdot \Big(1 - (1 - \gamma_{\text{rep}})\min\!\Big(1,\, \max_{0 \le j < L'} \eta_j (\hat{\phi}_i^\top u_j)^2\Big)\Big),
\end{equation}
where $\hat{\phi}_i = \phi_i / \|\phi_i\|_2$, and entries with $\omega_i < \omega_{\min}$ are pruned. Algorithm~\ref{alg:habit} lists the full step loop. On a single CPU thread, a zero-token local hit step (\texttt{decide} plus normal feedback) takes \LatMgLocalMedMs{}--\LatMcLocalMedMs{}\,ms median (P95 \LatMgLocalPnfiveMs{}--\LatMcLocalPnfiveMs{}\,ms), a rank-1 shift reset takes \LatMgShiftMedMs{}--\LatMcShiftMedMs{}\,ms median, and a wakeup compilation rehearsal step takes \LatMgSgdMedMs{}--\LatMcSgdMedMs{}\,ms median (P95 \LatMgSgdPnfiveMs{}--\LatMcSgdPnfiveMs{}\,ms; Appendix~\ref{app:compute}).

\begin{algorithm}[t]
\caption{\texttt{HabitController} Step Loop (Aligned with Implementation)}
\label{alg:habit}
\begin{algorithmic}
\REQUIRE Normalized $\phi_t$ ($\|\phi_t\|_2 \le 1$), inverse cov.\ $P_{t-1}$, \texttt{tanh} MLP $\theta$, outcome predictors $V$, FIFO ring replay $\mathcal{R}$, local trace $\mathcal{E}$ (len $\le L$).
\STATE Compute $\sigma_{\text{epi}} \leftarrow \sqrt{\phi_t^\top P_{t-1}\phi_t}$, $(p, a^\star) \leftarrow \text{MLP}_\theta(\phi_t)$, $\hat{y} \leftarrow V_{a^\star}\phi_t$.
\STATE Set $w_t \leftarrow 1$ if library empty, prev.\ fail/hazard, stagnation, $\sigma_{\text{epi}} > \tau_{\text{epi}}$, pending surprise wake, $\hat{y}_0 < \tau_{\text{ok}}$, or $(p_{(1)}, \text{dom})$ fails scaled dominance; else $w_t \leftarrow 0$.
\IF{$w_t = 1$}
  \STATE Query System-2 LLM for $a_t$; execute $a_t$, observe $(y_t, \text{ok}, \text{prog}, \text{haz})$; clear pending surprise flag.
  \STATE Apply Sherman-Morrison update to $P_t$ using $\phi_t$ (unconditional on completed wakeup).
  \IF{$\text{ok} \land \text{prog} \land \neg\text{haz}$ (after $m_{\text{prom}}$ demos for new actions)}
    \STATE Unquarantine $a_t$; push $(\phi_t, a_t, 1.0)$ to ring $\mathcal{R}$; run 12-step minibatch SGD on $\theta$; update $V_{a_t}$ via LMS.
  \ENDIF
\ELSE
  \STATE Execute local habit $a_t \leftarrow a^\star$; observe $(y_t, \text{ok}, \text{prog}, \text{haz})$; append $\phi_t$ to $\mathcal{E}$; update $V_{a_t}$ via LMS and compute $s_t$.
  \IF{$\neg(\text{ok} \land \text{prog} \land \neg\text{haz})$}
    \STATE Suppress $a_t$ logit (2 steps); quarantine $a_t$ if consecutive fails $\ge q_{\text{fail}}$.
  \ENDIF
  \IF{$s_t > \tau_{\text{surp}}$ \textbf{or} $\text{haz}$}
    \STATE Apply sequential rank-1 inflation (Eq.~\ref{eq:rank1}) along $\mathcal{E}$, decay/prune $\mathcal{R}$ (Eq.~\ref{eq:replay_decay}), and set pending surprise wake; keep $P_t$ updated.
  \ELSE
    \STATE $P_t \leftarrow P_{t-1}$.
  \ENDIF
\ENDIF
\end{algorithmic}
\end{algorithm}

\begin{figure*}[t]
\centering
\includegraphics[width=0.94\textwidth]{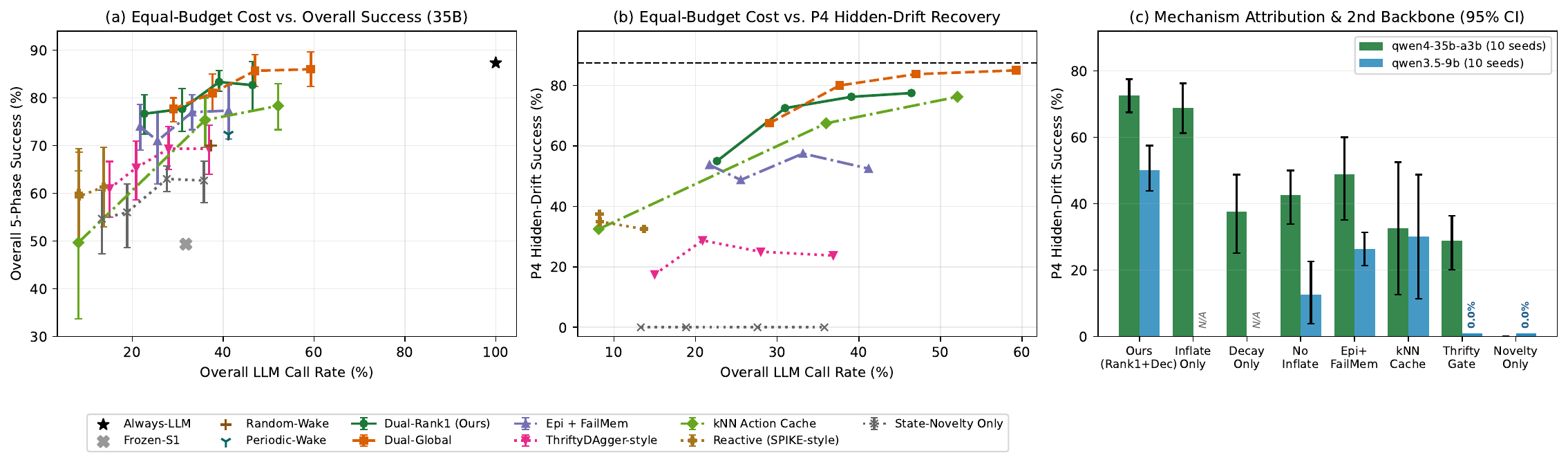}
\caption{\textbf{MiniGrid 5-Phase Continual Shift \& Reversal (10 seeds).} (a) Cost vs.\ overall 5-phase success on \texttt{qwen4-35b-a3b} (95\% CI). (b) Cost vs.\ P4 hidden pad-reversal recovery; \texttt{Dual-Rank1} outperforms \texttt{ThriftyDAgger}-style, \texttt{Epi+FailMem}, \texttt{kNN Cache}, and \texttt{State-Novelty Only} (0\%). (c) Mechanism attribution across 35B and 9B backbones (\emph{N/A}: not run on 9B; \textbf{0.0\%}: measured zero recovery); removing rank-1 inflation (\texttt{No-Inflate}, \texttt{Decay-Only}) drops P4 recovery by 30--35\,pp.}
\label{fig:minigrid}
\end{figure*}

\subsection{Tightened Epistemic-Wakeup Bound and Denoising Scope}

\begin{theorem}[Epistemic-Wakeup Upper Bound and Global-Reset Lower Bound]
\label{thm:sublinear}
Consider \texttt{HabitController} with $\|\phi_t\|_2 \le 1$, $P_0 = \lambda^{-1}I_d$ ($\lambda > 0$), $\gamma_{\text{reset}} \in (0,1]$, trace length $L$, and no service interruptions, so every step with $\sigma_{\text{epi}}(\phi_t) > \tau_{\text{epi}}$ triggers a completed wakeup $t \in \mathcal{W}$ updating $P_t$ via Sherman-Morrison. If sequential rank-1 inflation (Eq.~\ref{eq:rank1}) fires at $M$ surprise/hazard events:
\begin{enumerate}
\item \textbf{Tightened Epistemic Upper Bound.} The total count of epistemic-threshold exceedances $N_{\text{epi}}(T) = \sum_{t=1}^T \mathbb{I}[\sigma_{\text{epi}}(\phi_t) > \tau_{\text{epi}}]$ satisfies
\[
N_{\text{epi}}(T) \le \frac{d\log\!\big(1 + \frac{T}{d\lambda}\big) + ML\log\!\big(1 + \frac{T}{\lambda}\big)}{\log(1 + \tau_{\text{epi}}^2)},
\]
which is sublinear ($N_{\text{epi}}(T) = o(T)$) whenever $(d + ML)\log T = o(T)$.
\item \textbf{Global-Reset Collateral Lower Bound.} Suppose all $d$ orthonormal basis directions are saturated ($e_i^\top P e_i \le \tau_{\text{epi}}^2/2$) and $M$ drift cycles occur solely within $\operatorname{span}(e_1)$ followed by revisiting $e_2, \dots, e_d$. Isotropic resets $P \leftarrow (1-\gamma)P + \gamma\lambda^{-1}I_d$ with $\gamma/\lambda > \tau_{\text{epi}}^2$ incur at least $M(d-1) = \Omega(Md)$ collateral epistemic exceedances on $e_2, \dots, e_d$, whereas rank-1 inflation with trace vectors confined to $\operatorname{span}(e_1)$ incurs $0$.
\item \textbf{Single-Update Overlap Spillover.} For a retained unit feature $\phi_{\text{old}}$ with squared cosine overlap $\rho^2 = (\phi_{\text{old}}^\top u)^2$ against a rank-1 update direction $u$, directional variance $\phi_{\text{old}}^\top P \phi_{\text{old}}$ increases by at most $\alpha \rho^2 \le \gamma_{\text{reset}}\lambda^{-1}\rho^2$.
\end{enumerate}
\end{theorem}

\noindent\emph{Scope Remark.} Proof in Appendix~\ref{app:proofs} via the Matrix Determinant Lemma and Elliptical Potential technique \citep{abbasi2011oful}. Theorem~\ref{thm:sublinear} bounds the \emph{epistemic wakeup component} $N_{\text{epi}}(T)$, not total LLM calls $N_{\text{LLM}}(T)$: when a periodic same-habit stagnation cap $n_{\text{same}} < \infty$ is enabled, repeating one habit indefinitely forces $N_{\text{LLM}}(T) = \Theta(T)$ even with $N_{\text{epi}}(T) = O(1)$.

\begin{proposition}[Local Majority Denoising vs.\ Correlated-Bias Ceiling]
\label{prop:denoise}
In a simplified local aggregation model at a fixed state $\phi$ with unique optimal action $a^\star$, suppose $m$ teacher queries independently return $a^\star$ with probability $1 - \eta > 1/2$. Majority aggregation selects a non-optimal action with probability at most $\exp(-2m(1/2-\eta)^2)$. Conversely, if a deterministic (e.g.\ temperature-$0$) teacher outputs a systematic wrong action $a_{\text{wrong}}$ on a state cluster, unfiltered aggregation converges to $a_{\text{wrong}}$ with probability $1$; physical compilation filtering ($\text{ok}=1$) prevents $a_{\text{wrong}}$ from entering the habit store, though discovering $a^\star$ still requires the teacher to eventually demonstrate $a^\star$.
\end{proposition}

\section{Experiments}
\label{sec:experiments}

We evaluate \texttt{HabitController} across \TotalLiveRuns{} completed live-LLM benchmark runs (\TotalLiveCalls{} effective calls, \TotalLiveHours{}\,h of local model wait; \TotalAllCalls{} calls and \TotalAllHours{}\,h including one archived interrupted run). Experiments span two quantized open-weight backbones, \texttt{qwen4-35b-a3b} (35B MoE, 3B active, Q4\_K\_XL) and \texttt{qwen3.5-9b} (9B dense), in both non-thinking and native test-time thinking modes, alongside 30-seed paired scaling/overlap and 50-seed controlled CPU suites. The \TotalLiveRuns{} live runs aggregate multi-point threshold sweeps over $n=10$ seeds on MiniGrid and Crafter 35B, $n=5$ seeds on Crafter 9B, and $n=3$ repeats on a real-time 3D Minecraft systems check (Appendix~\ref{app:minecraft}). Appendices~\ref{app:extra}--\ref{app:compute} provide extended tables, mechanism switches, verbatim prompts, hyperparameters, and call ledgers.

\subsection{Protocol, Baselines, and Budget-Matching Rules}
\label{sec:protocol}

To compare methods at equal query cost, we linearly interpolate each threshold-swept baseline per seed at \texttt{HabitController}'s realized call rate on that seed. When a seed lies outside a baseline's swept interval, we clamp to the nearest swept endpoint and report both the strict in-range seed count and an un-clamped sensitivity check on strictly bracketed seeds. Primary paired comparisons use two-sided exact sign-flip permutation tests ($2^{10}$ flips at $n=10$) with Holm-Bonferroni correction across each benchmark's pre-specified primary test family, paired with 5,000-resample bootstrap 95\% confidence intervals (CIs).

We compare \texttt{HabitController} (\texttt{Dual-Rank1}) against \texttt{Always-LLM} (100\% calls), \texttt{Frozen-S1} (compiled during warmup then frozen), and three families of baselines. First, among single-signal and cache gates, we test \texttt{State-Novelty Only} ($\sigma_{\text{epi}}$ without surprise or failure resets), \texttt{Reactive} (\textsc{SPIKE}-style post-hoc failure/stagnation wakeup without $\sigma_{\text{epi}}$), and \texttt{kNN Action Cache} (cosine nearest-neighbor lookup over verified state-action pairs, sweeping similarity and random re-validation probability \texttt{val}). Within interactive imitation, we evaluate \texttt{ThriftyDAgger}-style ($\sigma_{\text{epi}}$ plus learned risk $\hat{y}_{t,0} < \tau_{\text{ok}}$ without covariance inflation or failure resets) and \texttt{Epi+FailMem} ($\sigma_{\text{epi}}$ plus an explicit cosine memory of recent failed state directions cleared upon verified teacher recovery). Second, among non-stationary reset and budget controls, we test \texttt{Dual-Global} (isotropic reset $(1-\gamma_{\text{reset}})P + \gamma_{\text{reset}}\lambda^{-1}I_d$ with global replay decay) as well as target-rate-calibrated \texttt{Random-Wake} and \texttt{Periodic-Wake} (which retain confidence fallbacks and thus run at slightly higher realized call rates). Third, we run four mechanism ablations: \texttt{No-Inflate} (disabling both covariance inflation and replay decay while keeping surprise/failure wakeups), \texttt{Inflate-Only} (rank-1 inflation without replay decay), \texttt{Decay-Only} (subspace replay decay without covariance inflation), and \texttt{Sym-Surprise} (symmetric outcome error). Table~\ref{tab:switches} in Appendix~\ref{app:details} lists all switch settings.

\subsection{MiniGrid 5-Phase Continual Shift \texorpdfstring{\&}{and} Reversal (10 Seeds, 35B \texorpdfstring{\&}{and} 9B)}
\label{sec:minigrid}

Built on \textsc{MiniGrid} \citep{chevalier2023minigrid}, a single persistent controller runs across 30 continual episodes per seed ($d=\HpMgDim{}$ first-person $7\times 7$ features, 10 seeds). Phase \textbf{P1} (8 episodes) is a two-pad room where \texttt{green\_pad} gives $+1$ goal reward and \texttt{blue\_pad} gives a $-1$ trap penalty. \textbf{P2} (5 episodes) switches abruptly to an unseen \texttt{MiniGrid-LavaGapS5-v0} lethal lava corridor, and \textbf{P3} (5 episodes) returns to the P1 room. \textbf{P4} (8 episodes) introduces hidden same-room reward reversal: \texttt{green\_pad} becomes the $-1$ trap and \texttt{blue\_pad} becomes the $+1$ goal under identical room layouts. Finally, \textbf{P5} (4 episodes) returns to \texttt{LavaGapS5} to measure cross-task collateral re-wakeups between distinct task features that still share generic wall and bias channels (rather than idealized $\rho=0$ orthogonality). Every arm receives the exact same prompt template with objective step feedback and basic pad-avoidance rules (Appendix~\ref{app:details}), isolating wakeup timing and habit invalidation.

\begin{table*}[t]
\centering
\caption{MiniGrid 5-Phase Continual Reversal on \texttt{qwen4-35b-a3b} (10 seeds, \MgThreeFiveRuns{} runs, \MgThreeFiveCalls{} calls; default points plus per-seed matched-rate interpolations). Lower is better for Call Rate, P2 Lava deaths, P3/P5 call rates, and Wait.}
\label{tab:minigrid35}
\scriptsize
\setlength{\tabcolsep}{4.5pt}
\begin{tabular}{@{}lccccccc@{}}
\toprule
Method (10 Seeds, 35B) & Overall (\%) & Call Rate & P2 Lava & P3 Call Rate & P4 Drift (\%) & P5 Call Rate & Wait (s) \\
\midrule
Always-LLM & \MgAlwaysOverall{}$\pm$\MgAlwaysOverallStd{} & \MgAlwaysRate{} & \MgAlwaysPLava{} & \MgAlwaysPReturn{} & \MgAlwaysPDrift{} & \MgAlwaysPOrtho{} & \MgAlwaysWait{} \\
Frozen-S1 & \MgFrozenOverall{}$\pm$\MgFrozenOverallStd{} & \MgFrozenRate{} & \MgFrozenPLava{} & \MgFrozenPReturn{} & \MgFrozenPDrift{} & \MgFrozenPOrtho{} & \MgFrozenWait{} \\
Reactive (SPIKE-style) & \MgReactOverall{}$\pm$\MgReactOverallStd{} & \MgReactRate{} & \MgReactPLava{} & \MgReactPReturn{} & \MgReactPDrift{} & \MgReactPOrtho{} & \MgReactWait{} \\
State-Novelty Only & \MgEpiOverall{}$\pm$\MgEpiOverallStd{} & \MgEpiRate{} & \MgEpiPLava{} & \MgEpiPReturn{} & \MgEpiPDrift{} & \MgEpiPOrtho{} & \MgEpiWait{} \\
Random-Wake (target-cal.) & \MgRandomOverall{}$\pm$\MgRandomOverallStd{} & \MgRandomRate{} & \MgRandomPLava{} & \MgRandomPReturn{} & \MgRandomPDrift{} & \MgRandomPOrtho{} & \MgRandomWait{} \\
Periodic-Wake (target-cal.) & \MgPeriodicOverall{}$\pm$\MgPeriodicOverallStd{} & \MgPeriodicRate{} & \MgPeriodicPLava{} & \MgPeriodicPReturn{} & \MgPeriodicPDrift{} & \MgPeriodicPOrtho{} & \MgPeriodicWait{} \\
\midrule
ThriftyDAgger-style (def.\ / eq.-rate) & \MgThriftyOverall{} / --- & \MgThriftyRate{} & \MgThriftyPLava{} & \MgThriftyPReturn{} & \MgThriftyPDrift{} / \MgTestEqDriftThriftyMeanB{} & \MgThriftyPOrtho{} & \MgThriftyWait{} \\
kNN Cache (\texttt{val}=0.25 / eq.-rate) & \MgKnnValOverall{} / \MgTestEqOvKnnMeanB{} & \MgKnnValRate{} & \MgKnnValPLava{} & \MgKnnValPReturn{} & \MgKnnValPDrift{} / \MgTestEqDriftKnnMeanB{} & \MgKnnValPOrtho{} & \MgKnnValWait{} \\
Epi + FailMem (default) & \MgFailMemOverall{}$\pm$\MgFailMemOverallStd{} & \MgFailMemRate{} & \MgFailMemPLava{} & \MgFailMemPReturn{} & \MgFailMemPDrift{} & \MgFailMemPOrtho{} & \MgFailMemWait{} \\
No-Inflate (no infl., no decay) & \MgNoInflateOverall{}$\pm$\MgNoInflateOverallStd{} & \MgNoInflateRate{} & \MgNoInflatePLava{} & \MgNoInflatePReturn{} & \MgNoInflatePDrift{} & \MgNoInflatePOrtho{} & \MgNoInflateWait{} \\
Decay-Only (replay decay only) & \MgDecayOnlyOverall{}$\pm$\MgDecayOnlyOverallStd{} & \MgDecayOnlyRate{} & \MgDecayOnlyPLava{} & \MgDecayOnlyPReturn{} & \MgDecayOnlyPDrift{} & \MgDecayOnlyPOrtho{} & \MgDecayOnlyWait{} \\
Inflate-Only (rank-1 infl.\ only) & \MgInflateOnlyOverall{}$\pm$\MgInflateOnlyOverallStd{} & \MgInflateOnlyRate{} & \MgInflateOnlyPLava{} & \MgInflateOnlyPReturn{} & \MgInflateOnlyPDrift{} & \MgInflateOnlyPOrtho{} & \MgInflateOnlyWait{} \\
Dual-Global (def.\ / eq.-rate P5) & \MgGlobalOverall{}$\pm$\MgGlobalOverallStd{} & \MgGlobalRate{} & \MgGlobalPLava{} & \MgGlobalPReturn{} & \MgGlobalPDrift{} & \MgGlobalPOrtho{} / \MgEqGlobalOrthoRate{} & \MgGlobalWait{} \\
\textbf{Dual-Rank1 (\texttt{HabitController})} & \textbf{\MgOursOverall{}$\pm$\MgOursOverallStd{}} & \textbf{\MgOursRate{}} & \textbf{\MgOursPLava{}} & \textbf{\MgOursPReturn{}} & \textbf{\MgOursPDrift{}} & \textbf{\MgOursPOrtho{}} & \textbf{\MgOursWait{}} \\
\bottomrule
\end{tabular}
\end{table*}

Table~\ref{tab:minigrid35} and Figure~\ref{fig:minigrid} report the 10-seed \texttt{qwen4-35b-a3b} results, where all 7 pre-specified Holm-corrected primary tests pass. Relative to \texttt{Always-LLM}, \texttt{HabitController} cuts LLM calls by \MgOursCallReduction{} (\MgOursCalls{} vs.\ \MgAlwaysCalls{}, $p_{\text{Holm}}=\MgTestCallsAlwaysPholm$) and wait time by \MgOursWaitReduction{}, trading \MgOursVsAlwaysLossPP{}\,pp in overall 5-phase success (\MgOursOverall{} vs.\ \MgAlwaysOverall{}, $p_{\text{raw}}=\MgOursVsAlwaysPraw{}$). On the abrupt P2 corridor shift, proactive $\sigma_{\text{epi}}$ gating keeps lava deaths at \MgOursPLava{}, compared with \MgFrozenPLava{} for \texttt{Frozen-S1} and \MgReactPLava{} for \texttt{Reactive}, while needing only \MgOursPReturn{} calls upon returning to P3.

On P4 hidden pad reversal, \texttt{State-Novelty Only} scores \MgEpiPDrift{} across all four swept thresholds because state features remain familiar. \texttt{HabitController} recovers to \MgOursPDrift{}, beating \texttt{State-Novelty Only} ($p_{\text{Holm}}=\MgTestDriftEpiPholm$) and default \texttt{Epi+FailMem} (\MgFailMemPDrift{} at \MgFailMemRate{} calls, $p_{\text{Holm}}=\MgTestDriftFailMemPholm$); even when swept up to 41.3\% calls, \texttt{Epi+FailMem} never exceeds 57.5\% (Figure~\ref{fig:minigrid}b). At matched per-seed call rate, \texttt{HabitController} also outperforms \texttt{kNN Cache} on P4 (\MgTestEqDriftKnnMeanB{}, $p_{\text{Holm}}=\MgTestEqDriftKnnPholm$) and overall (\MgTestEqOvKnnDiffPP{}\,pp, $p_{\text{Holm}}=\MgTestEqOvKnnPholm$), with \MgEqKnnInRange{}/10 seeds strictly bracketed. Likewise, it outperforms equal-rate \texttt{ThriftyDAgger}-style (\MgTestEqDriftThriftyMeanB{}, $p_{\text{Holm}}=\MgTestEqDriftThriftyPholm$), where \MgEqThriftyInRange{}/10 seeds are strictly bracketed and 2/10 clamp at the upper sweep endpoint; restricting to the \MgEqThriftyInRange{} strictly bracketed seeds retains a \MgEqThriftyStrictDiffPP{}\,pp margin ($p_{\text{raw}}=\MgEqThriftyStrictPraw{}$).

Comparing covariance reset geometry, \texttt{Dual-Global} reaches slightly higher raw overall (\MgGlobalOverall{}), P4 (\MgGlobalPDrift{}), and P5 (\MgGlobalPOrthoSucc{} vs.\ \MgOursPOrthoSucc{}) accuracy by querying more often overall (\MgGlobalRate{}), and roughly matches \texttt{Dual-Rank1} in overall and P4 accuracy when interpolated down to \MgOursRate{} calls. That isotropic reset, however, forces \MgGlobalPOrtho{} P5 return calls versus \MgOursPOrtho{} for \texttt{Dual-Rank1} ($p_{\text{Holm}}=\MgTestOrthoGlobalPholm$). Even at matched overall call rate, \texttt{Dual-Global} still spends \MgEqGlobalOrthoRate{} calls on P5 ($p_{\text{raw}}=\MgEqGlobalOrthoPraw{}$ across all 10 seeds; \MgEqGlobalStrictOrthoRate{} at $p_{\text{raw}}=\MgEqGlobalStrictPraw{}$ on the \MgEqGlobalInRange{}/10 strictly bracketed seeds).

\begin{figure*}[t]
\centering
\includegraphics[width=0.94\textwidth]{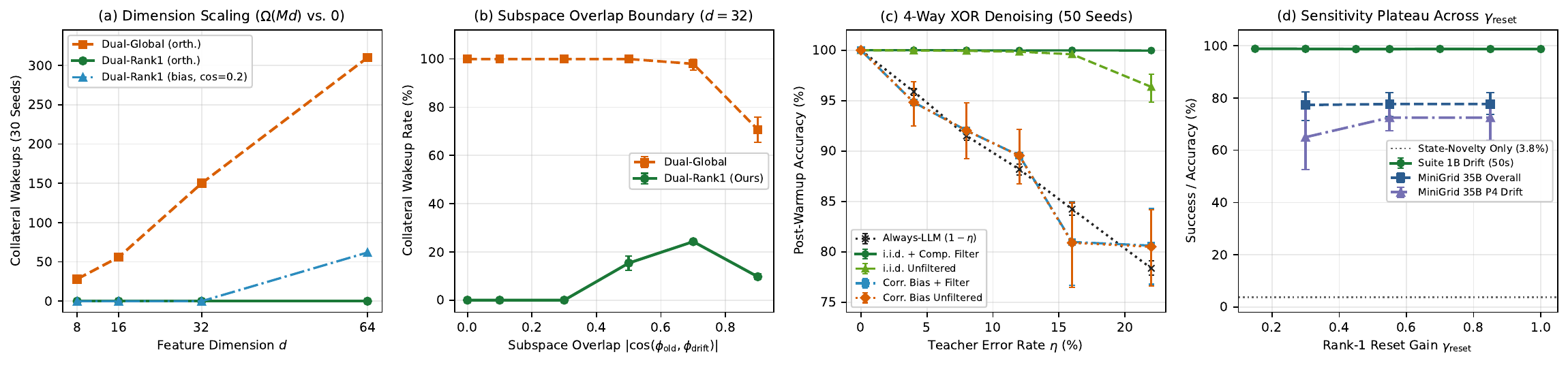}
\caption{\textbf{Controlled Scaling, Overlap Boundary, $2\times 2$ XOR Denoising, and Sensitivity.} (a) Paired 30-seed dimension scaling ($L=1$) confirms $\Omega(Md)$ collateral wakeups for \texttt{Dual-Global} vs.\ 0.0 for \texttt{Dual-Rank1}. (b) 30-seed overlap sweep ($d=32$) shows zero spillover up to $|\cos|=0.3$. (c) Clean 50-seed $2\times 2$ same-controller XOR sweep: all four arms coincide at $\eta=0\%$; online compilation denoises i.i.d.\ slips while deterministic correlated bias remains bounded near $1-\eta$. (d) Flat sensitivity plateau across $\gamma_{\text{reset}}$ on Suite 1B and live MiniGrid 35B.}
\label{fig:scaling}
\end{figure*}

Mechanism ablations isolate what drives P4 recovery. Removing rank-1 covariance inflation lowers P4 success by 30--35\,pp (\texttt{No-Inflate}: \MgNoInflatePDrift{}; \texttt{Decay-Only}: \MgDecayOnlyPDrift{}), whereas \texttt{Inflate-Only} reaches \MgInflateOnlyPDrift{} compared with \MgOursPDrift{} for full \texttt{Dual-Rank1} ($p_{\text{raw}}=\MgInflateVsOursPraw{}$). Directional covariance inflation thus accounts for nearly the entire recovery gain, while subspace replay decay adds only a small, statistically non-significant difference on this task. Repeating the benchmark on \texttt{qwen3.5-9b} (10 seeds, single default operating point per arm; Table~\ref{tab:minigrid9}) reproduces the same ordering. \texttt{Dual-Rank1} reaches \MgNineOursOverall{} overall (\MgNineOursCallReduction{} fewer calls) and \MgNineOursPDrift{} on P4 versus \MgNineNoInflatePDrift{} (\texttt{No-Inflate}), \MgNineFailMemPDrift{} (\texttt{Epi+FailMem}, $p_{\text{Holm}}=\MgNineTestDriftFailMemPholm$), and \MgNineEpiPDrift{} (\texttt{State-Novelty Only} and \texttt{Thrifty}), while reducing P5 return calls from \MgNineGlobalPOrtho{} (\texttt{Dual-Global}) to \MgNineOursPOrtho{} ($p_{\text{Holm}}=\MgNineTestOrthoGlobalPholm$). Finally, sweeping $\gamma_{\text{reset}}\in\{0.30, 0.55, 0.85\}$ live on 35B (10 seeds) keeps overall success at \MgGammaLowOverall{}, \MgOursOverall{}, and \MgGammaHighOverall{} and P4 recovery at \MgGammaLowPDrift{}, \MgOursPDrift{}, and \MgGammaHighPDrift{} (Figure~\ref{fig:scaling}d).

\begin{figure*}[t]
\centering
\includegraphics[width=0.95\textwidth]{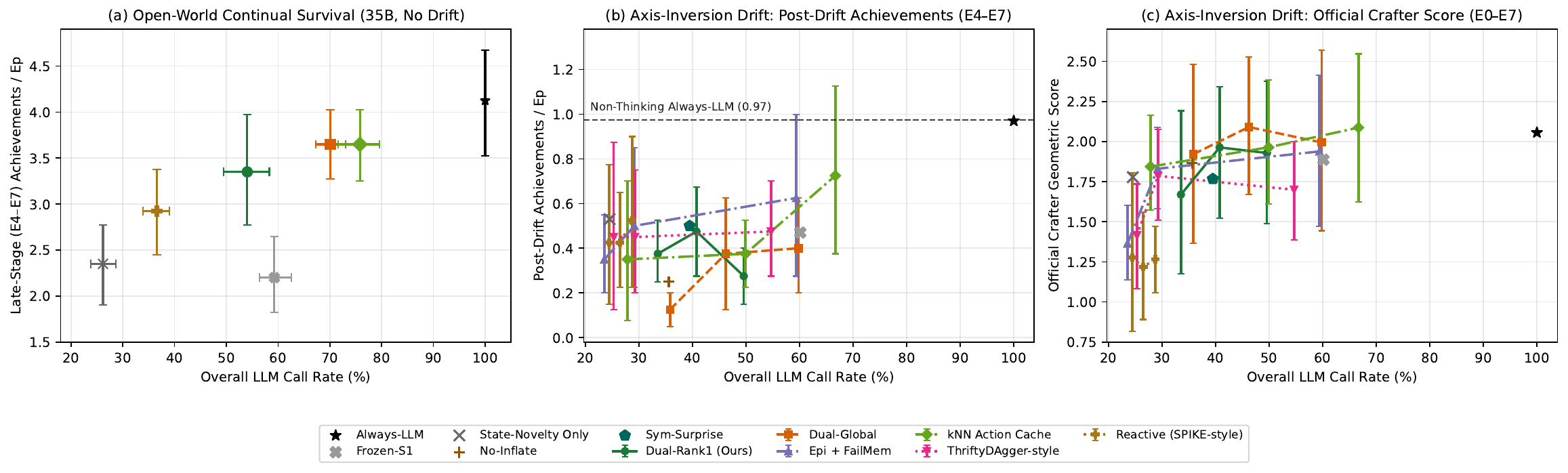}
\caption{\textbf{Crafter Non-Thinking Continual Survival \& Axis-Inversion Drift (35B, 10 seeds).} (a) Without drift, \texttt{Dual-Rank1} cuts calls by \CrCOursCallReduction{} while beating \texttt{State-Novelty Only} in late-stage achievements. (b--c) Under non-thinking axis-inversion drift, \texttt{Always-LLM} itself drops to \CrDAlwaysPost{} post-drift achievements/ep (teacher adaptation ceiling), compressing all controllers to 0.38--0.53 post-drift achievements while \texttt{Dual-Rank1} retains \CrDOursScoreRetention{} of full-run Crafter Score at \CrDOursRate{} calls.}
\label{fig:crafter_nt}
\end{figure*}

\begin{figure*}[t]
\centering
\includegraphics[width=0.90\textwidth]{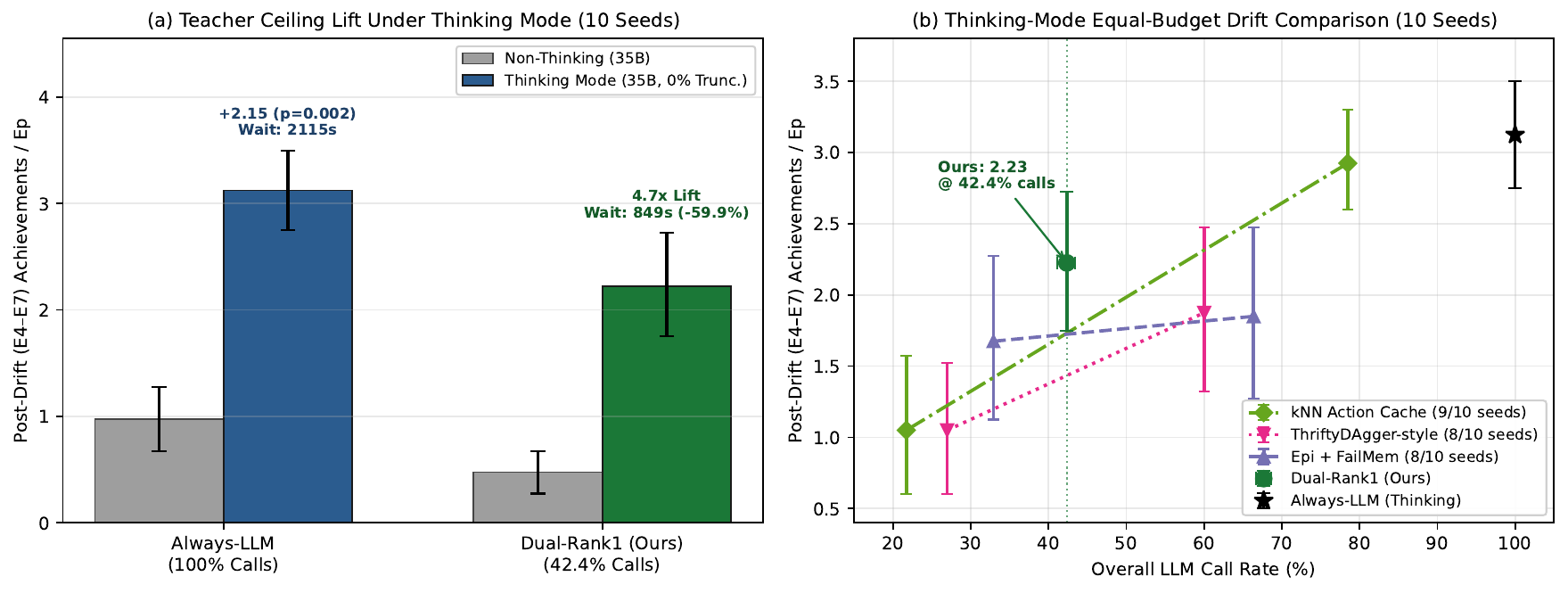}
\caption{\textbf{Crafter Thinking-Mode Teacher Lift \& Equal-Budget Comparison (35B, 10 seeds, 0\% truncation).} (a) Native test-time thinking raises \texttt{Always-LLM} post-drift achievements by \CrTAlwaysLift{} ($p=\CrTAlwaysLiftP$) and lifts \texttt{Dual-Rank1} \CrTOursLiftFactor{}$\times$ while cutting slow-thinking wait by \CrTOursWaitReduction{} (\CrTAlwaysWait{}\,s $\to$ \CrTOursWait{}\,s). (b) At matched \CrTOursRate{} call rate (10/10 seeds strictly bracketed), \texttt{Dual-Rank1} (\CrTOursPost{}) yields higher mean post-drift achievements than \texttt{kNN Cache} (9/10 seeds), \texttt{ThriftyDAgger}-style (8/10 seeds), and \texttt{Epi+FailMem} (8/10 seeds), though Holm-adjusted paired tests do not reach $p<0.05$ at $n=10$ ($p_{\text{Holm}}\in[\CrTMatchThriftyPholm{}, \CrTMatchFailMemPholm{}]$).}
\label{fig:crafter_think}
\end{figure*}

\subsection{Crafter Continual Survival, Drift, and Slow-Thinking Ceiling}
\label{sec:crafter}

We next test open-world survival in \textsc{Crafter} \citep{hafner2022crafter} using $d=\HpCrDim{}$ local $9\times 7$ viewport features and 16 active actions (excluding \texttt{noop} from the 17 environment actions). Each run spans 8 continual episodes with a 60-step cap, giving up to 59 agent decisions per episode after the initial reset step, over 10 seeds on 35B and 5 seeds on 9B. We evaluate two regimes: \emph{Continual Survival} without artificial shifts, and \emph{Axis-Inversion Drift}, where the four movement actions silently invert starting at episode E4 (prompts in Appendix~\ref{app:details}).

\begin{table*}[t]
\centering
\caption{Crafter 10-Seed 35B Summary: Continual Survival, Non-Thinking (NT) Drift, and Thinking-Mode Drift (0\% truncation; \texttt{eq.-rate} entries linearly interpolated per seed at \texttt{Dual-Rank1}'s exact \CrTOursRate{} call rate across 10/10 bracketed seeds).}
\label{tab:crafter}
\scriptsize
\setlength{\tabcolsep}{4.6pt}
\begin{tabular}{@{}llccccc@{}}
\toprule
Regime & Method & Crafter Score & Post Ach.\ (E4--E7) & Call Rate & Post Rate & Wait (s) \\
\midrule
Continual & Always-LLM & \CrCAlwaysScore{}$\pm$\CrCAlwaysScoreStd{} & \CrCAlwaysPost{} & \CrCAlwaysRate{} & \CrCAlwaysPostRate{} & \CrCAlwaysWait{} \\
(No Drift) & Frozen-S1 / State-Novelty Only & \CrCFrozenScore{} / \CrCEpiScore{} & \CrCFrozenPost{} / \CrCEpiPost{} & \CrCFrozenRate{} / \CrCEpiRate{} & \CrCFrozenPostRate{} / \CrCEpiPostRate{} & \CrCFrozenWait{} / \CrCEpiWait{} \\
 & Dual-Global / kNN Cache & \CrCGlobalScore{} / \CrCKnnScore{} & \CrCGlobalPost{} / \CrCKnnPost{} & \CrCGlobalRate{} / \CrCKnnRate{} & \CrCGlobalPostRate{} / \CrCKnnPostRate{} & \CrCGlobalWait{} / \CrCKnnWait{} \\
 & \textbf{Dual-Rank1 (Ours)} & \textbf{\CrCOursScore{}$\pm$\CrCOursScoreStd{}} & \textbf{\CrCOursPost{}} & \textbf{\CrCOursRate{}} & \textbf{\CrCOursPostRate{}} & \textbf{\CrCOursWait{}} \\
\midrule
Drift (NT) & Always-LLM & \CrDAlwaysScore{}$\pm$\CrDAlwaysScoreStd{} & \CrDAlwaysPost{} & \CrDAlwaysRate{} & \CrDAlwaysPostRate{} & \CrDAlwaysWait{} \\
 & Sym-Surprise / No-Inflate & \CrDSymScore{} / \CrDNoInflateScore{} & \CrDSymPost{} / \CrDNoInflatePost{} & \CrDSymRate{} / \CrDNoInflateRate{} & \CrDSymPostRate{} / \CrDNoInflatePostRate{} & \CrDSymWait{} / \CrDNoInflateWait{} \\
 & Dual-Global / \textbf{Dual-Rank1 (Ours)} & \CrDGlobalScore{} / \textbf{\CrDOursScore{}} & \CrDGlobalPost{} / \textbf{\CrDOursPost{}} & \CrDGlobalRate{} / \textbf{\CrDOursRate{}} & \CrDGlobalPostRate{} / \textbf{\CrDOursPostRate{}} & \CrDGlobalWait{} / \textbf{\CrDOursWait{}} \\
\midrule
Drift (Think) & Always-LLM (Thinking) & \CrTAlwaysScore{}$\pm$\CrTAlwaysScoreStd{} & \CrTAlwaysPost{} & \CrTAlwaysRate{} & \CrTAlwaysPostRate{} & \CrTAlwaysWait{} \\
 & kNN Cache (eq.-rate / high @\CrTKnnHighRate{}) & --- / \CrTKnnHighScore{} & \CrTMatchKnnVal{} / \CrTKnnHighPost{} & \CrTOursRate{} / \CrTKnnHighRate{} & --- / \CrTKnnHighPostRate{} & --- / \CrTKnnHighWait{} \\
 & Thrifty (eq.-rate / high @\CrTThriftyHighRate{}) & --- / \CrTThriftyHighScore{} & \CrTMatchThriftyVal{} / \CrTThriftyHighPost{} & \CrTOursRate{} / \CrTThriftyHighRate{} & --- / \CrTThriftyHighPostRate{} & --- / \CrTThriftyHighWait{} \\
 & Epi+FailMem (eq.-rate / high @\CrTFailHighRate{}) & --- / \CrTFailHighScore{} & \CrTMatchFailMemVal{} / \CrTFailHighPost{} & \CrTOursRate{} / \CrTFailHighRate{} & --- / \CrTFailHighPostRate{} & --- / \CrTFailHighWait{} \\
 & \textbf{Dual-Rank1 (Ours, Thinking)} & \textbf{\CrTOursScore{}$\pm$\CrTOursScoreStd{}} & \textbf{\CrTOursPost{}} & \textbf{\CrTOursRate{}} & \textbf{\CrTOursPostRate{}} & \textbf{\CrTOursWait{}} \\
\bottomrule
\end{tabular}
\end{table*}

In continual survival without drift (Table~\ref{tab:crafter}, Figure~\ref{fig:crafter_nt}a), \texttt{Dual-Rank1} attains \CrCOursPost{} E4--E7 achievements at \CrCOursRate{} calls. This cuts total calls by \CrCOursCallReduction{} relative to \texttt{Always-LLM} ($p_{\text{Holm}}=\CrCTestCallsPholm$, trading 0.77 late achievements) and by 16.0\,pp relative to \texttt{Dual-Global} ($p_{\text{Holm}}=\CrCTestGlobalPholm$). At the same time, it outperforms \texttt{State-Novelty Only} (\CrCEpiPost{}, $+1.00$, $p_{\text{Holm}}=\CrCTestEpiPholm$) and trends above \texttt{Frozen-S1} (\CrCFrozenPost{}, $+1.15$, $p_{\text{raw}}=\CrCTestFrozenPraw{}$, $p_{\text{Holm}}=\CrCTestFrozenPholm{}$). Under non-thinking axis-inversion drift (Figure~\ref{fig:crafter_nt}b--c), \texttt{Dual-Rank1} cuts calls by \CrDOursCallReduction{} ($p_{\text{Holm}}=\CrDTestCallsPholm$) and uses 5.5\,pp fewer calls than \texttt{Dual-Global} ($p_{\text{Holm}}=\CrDTestGlobalPholm$). Full-run Crafter Score retains \CrDOursScoreRetention{} of \texttt{Always-LLM} (\CrDOursScore{} vs.\ \CrDAlwaysScore{}) mostly from E0--E3 progress, whereas post-drift E4--E7 achievements retain \CrDOursPostRetention{} (\CrDOursPost{} vs.\ \CrDAlwaysPost{}), and asymmetric surprise ties symmetric surprise (\CrDSymPost{}, $p_{\text{raw}}=\CrDSymVsOursPraw{}$). Inspection of the teacher explains why: non-thinking \texttt{Always-LLM} drops from 3.63 pre-drift achievements to \CrDAlwaysPost{} post-drift (\CrNineAlwaysPost{} on 9B; Table~\ref{tab:suite1}), leaving almost no teacher headroom across any controller (0.38--0.53).

To test whether stronger step-level reasoning raises this teacher ceiling, we enable native test-time thinking on \texttt{qwen4-35b-a3b} (4,096 max tokens, 0\% truncation across all \CrEfStageOneCalls{}+\CrEfStageTwoCalls{} completed calls; Figure~\ref{fig:crafter_think}, Table~\ref{tab:crafter}). Thinking lifts \texttt{Always-LLM} post-drift achievements from \CrDAlwaysPost{} to \CrTAlwaysPost{} (\CrTAlwaysLift{}, 95\% CI $[\CrTAlwaysLiftLo{}, \CrTAlwaysLiftHi{}]$, $p=\CrTAlwaysLiftP$, higher on 10/10 seeds) at a cost of \CrTAlwaysWait{}\,s wait per seed. With this stronger teacher, \texttt{Dual-Rank1} rises \CrTOursLiftFactor{}$\times$ from \CrDOursPost{} to \CrTOursPost{} while querying on \CrTOursRate{} of steps (\CrTOursCallReduction{} fewer calls), reducing cumulative LM wait by \CrTOursWaitReduction{} to \CrTOursWait{}\,s and trading $0.90$ post-drift achievements against \texttt{Always-LLM} ($p_{\text{raw}}=\CrTOursVsAlwaysPraw{}$).

At matched \CrTOursRate{} call rate (10/10 seeds strictly bracketed), \texttt{Dual-Rank1} (\CrTOursPost{}) records higher mean post-drift achievements than all three interpolated baselines. Specifically, it gains \CrTMatchThriftyDiff{} (+\CrTMatchThriftyRelPct{}, 95\% CI $[\CrTMatchThriftyLo{}, \CrTMatchThriftyHi{}]$, \CrTMatchThriftyWins{}/10 seeds, $p_{\text{raw}}=\CrTMatchThriftyPraw{}$, $p_{\text{Holm}}=\CrTMatchThriftyPholm{}$) over \texttt{ThriftyDAgger}-style (\CrTMatchThriftyVal{}); \CrTMatchKnnDiff{} (+\CrTMatchKnnRelPct{}, CI $[\CrTMatchKnnLo{}, \CrTMatchKnnHi{}]$, \CrTMatchKnnWins{}/10 seeds, $p_{\text{raw}}=\CrTMatchKnnPraw{}$, $p_{\text{Holm}}=\CrTMatchKnnPholm{}$) over \texttt{kNN Cache} (\CrTMatchKnnVal{}); and \CrTMatchFailMemDiff{} (+\CrTMatchFailMemRelPct{}, CI $[\CrTMatchFailMemLo{}, \CrTMatchFailMemHi{}]$, \CrTMatchFailMemWins{}/10 seeds, $p_{\text{raw}}=\CrTMatchFailMemPraw{}$, $p_{\text{Holm}}=\CrTMatchFailMemPholm{}$) over \texttt{Epi+FailMem} (\CrTMatchFailMemVal{}). Its sample mean also exceeds higher-budget \texttt{Thrifty@}\CrTThriftyHighRate{} (\CrTThriftyHighPost{}) and \texttt{Epi+FailMem@}\CrTFailHighRate{} (\CrTFailHighPost{}), although none of the three paired sign-flip tests reaches $p_{\text{Holm}} < 0.05$ at $n=10$. Per-episode query trajectories explain the budget allocation difference: lowering $\tau_{\text{epi}}$ causes high-rate \texttt{Thrifty} and \texttt{Epi+FailMem} to spend \CrTThriftyHighPreRate{}--\CrTFailHighPreRate{} calls before drift (E0--E3) versus \CrTOursPreRate{} for \texttt{Dual-Rank1}, then drop to \CrTThriftyHighPostRate{}--\CrTFailHighPostRate{} after drift once states saturate (vs.\ \CrTOursPostRate{} for \texttt{Dual-Rank1}).

\subsection{Controlled Scaling, Overlap, \texorpdfstring{$2\times 2$}{2x2} XOR Denoising, and Sensitivity}
\label{sec:controlled}

Figure~\ref{fig:scaling} and Appendix~\ref{app:extra} examine each theoretical boundary in controlled 30-seed and 50-seed CPU suites. In paired 30-seed dimension scaling ($L=1$, Figure~\ref{fig:scaling}a) using identical random orthogonal bases per seed, \texttt{Dual-Global} collateral wakeups grow linearly from \ScGlobalEightCollat{} at $d=8$ to \ScGlobalSixtyFourCollat{} at $d=64$. \texttt{Dual-Rank1} remains at \ScRankOneEightCollat{}--\ScRankOneSixtyFourCollat{}, and exact $N_{\text{epi}}(T)$ exhibits \ScTheoremOneViolations{} violations of Theorem~\ref{thm:sublinear}(1) across all \ScTheoremOneTotalRuns{} paired \texttt{rank1} runs. Adding a shared bias coordinate ($\cos=0.20$) keeps \texttt{Dual-Rank1} collateral wakeups at 0.0 through $d=32$ and \ScBiasRankOneSixtyFourCollat{} (vs.\ 310.0) at $d=64$.

Varying subspace overlap directly at $d=32$ (30 seeds, Figure~\ref{fig:scaling}b), \texttt{Dual-Rank1} incurs \OvRankOneZeroRate{} collateral wakeups up to $|\cos|=0.3$ (vs.\ \OvGlobalThreeRate{} for \texttt{Dual-Global}). At $|\cos|\in\{0.5, 0.7, 0.9\}$, spillover rises to \OvRankOneFiveRate{}, \OvRankOneSevenRate{}, and \OvRankOneNineRate{}, remaining below \texttt{Dual-Global} (\OvGlobalFiveRate{}, \OvGlobalSevenRate{}, \OvGlobalNineRate{}); the dip at $0.9$ occurs because nearly collinear safe and drifted directions share post-drift updates.

To test Proposition~\ref{prop:denoise} without controller confounds, our 50-seed $2\times 2$ XOR sweep (Figure~\ref{fig:scaling}c) runs the identical \texttt{dual\_surprise} controller on identical state streams while toggling only teacher-error correlation and compilation filtering ($\text{ok}$ check). All four arms coincide at $\eta=0\%$ (\XorZeroIidFilt{} post-warmup accuracy at \XorZeroCallRate{} calls). At $\eta=22\%$ (\texttt{Always-LLM} \XorTwentyTwoAlways{}), online compilation denoises i.i.d.\ teacher slips to \XorTwentyTwoIidUnfilt{} without filtering (\XorTwentyTwoIidUnfiltRate{} calls) and \XorTwentyTwoIidFilt{} at \XorTwentyTwoCallRate{} calls with filtering. Under deterministic octant-correlated bias, both filtered (\XorTwentyTwoCorFilt{}, \XorTwentyTwoCorFiltRate{} calls) and unfiltered (\XorTwentyTwoCorUnfilt{}, \XorTwentyTwoCorUnfiltRate{} calls) arms stay near the $1-\eta$ teacher ceiling: physical filtering blocks bad actions from entering replay and cuts query rate, but cannot synthesize an action the biased teacher never demonstrates. Finally, sweeping $\gamma_{\text{reset}} \in [0.30, 1.00]$ and $(\gamma_{\text{reset}}, \gamma_{\text{rep}})$ across a 50-seed 9-point grid (Figure~\ref{fig:scaling}d, Table~\ref{tab:sens2d}) keeps Suite 1A post-split accuracy within [\SensOneAPostMin{}, \SensOneAPostMax{}] and Suite 1B hidden-drift accuracy within [\SensOneBPostMin{}, \SensOneBPostMax{}], compared with \SensOneBEpiPost{} for \texttt{State-Novelty Only}.

\section{Limitations and Conclusion}
\label{sec:conclusion}

Our theoretical and empirical findings carry clear operating boundaries. Theorem~\ref{thm:sublinear} bounds only the epistemic-exceedance wakeup count $N_{\text{epi}}(T)$ under $(d+ML)\log T = o(T)$; total queries $N_{\text{LLM}}(T)$ also include confidence, risk, and periodic stagnation safeguards (which become $\Theta(T)$ if one habit repeats indefinitely), and reducing query rate trades modest task performance relative to \texttt{Always-LLM} (\MgOursVsAlwaysLossPP{}\,pp on MiniGrid 35B). Moreover, because base LM weights stay frozen and prompts provide basic domain action rules (Appendix~\ref{app:details}), compiled habits cannot surpass the awakened teacher's own post-drift reasoning ceiling, as seen under deterministic XOR bias and non-thinking Crafter drift. Geometrically, rank-1 inflation avoids collateral wakeups for $|\cos|\le 0.3$ but experiences partial spillover when task features share large overlap ($\rho \ge 0.5$ or shared bias at $d=64$).

On the empirical side, although Crafter thinking-mode point estimates favor \texttt{Dual-Rank1} over equal-rate baselines on 8--9/10 seeds, 10 seeds do not provide enough statistical power for Holm-adjusted significance, and asymmetric surprise tied symmetric surprise on non-thinking Crafter. In addition, our $3\times 3\times 200$ 3D Minecraft test (Appendix~\ref{app:minecraft}) is strictly a small-sample systems check: it cuts effective LLM calls by \McOursEffSavePct{} and LLM wait by $107.8$\,s, yet total start-to-finish wall-clock time was longer (\McOursWallMin{} vs.\ \McFullWallMin{}\,min) because local habits spent more active time executing in-world actions.

Within these boundaries, \texttt{HabitController} provides a practical zero-pretraining mechanism for amortizing slow LLM decisions online. Pairing Sherman-Morrison epistemic gating with outcome-shortfall surprise and directional rank-1 eligibility-trace inflation cuts redundant queries and slow-thinking wait time across continual shifts while recovering drifted habits without global covariance resets.

\section*{Impact Statement}
This work studies online fast-slow control to reduce redundant large language model queries during continual embodied interaction. Cutting 46\%--70\% of step-level LLM calls (and 60\% of LLM wait time under test-time thinking) lowers inference energy and response latency for interactive agents. A deployment risk of any online habit compiler is executing stale or miscompiled routines when environmental changes produce no immediate local shortfall; human oversight and hard domain safety checks remain necessary before running learned fast paths in physical or safety-critical settings.

\clearpage
\appendix
\onecolumn

\section{Complete Mathematical Proofs}
\label{app:proofs}

\paragraph{Proof of Proposition~\ref{prop:separation}.}
\emph{Part (1).} Let $\operatorname{supp}(P) = \{e_1, \dots, e_k\} \subset \mathbb{R}^d$ be orthonormal vectors drawn i.i.d.\ uniformly, with unique optimal action $f_1(e_i) = a_1$ for $t \le t_0 = \lfloor T/2 \rfloor$ and $f_2(e_i) = a_2 \neq a_1$ on a subset $S_{\text{drift}} \subseteq \operatorname{supp}(P)$ of mass $p_0 = |S_{\text{drift}}|/k > 0$ for $t > t_0$, where choosing $a \neq f_2(e_i)$ incurs loss $\ge c > 0$. Whenever $e_i$ has triggered $m_i > \tau_{\text{epi}}^{-2} - \lambda$ completed covariance updates, $\sigma_{\text{epi}}(e_i) = (\lambda + m_i)^{-1/2} \le \tau_{\text{epi}}$. Thus each $e_i$ can wake a pure $\sigma_{\text{epi}}$-threshold gate at most $\lceil \tau_{\text{epi}}^{-2} \rceil$ times over the entire horizon; once saturated prior to $t_0$ (after which the local policy compiled on $t \le t_0$ outputs $a_1$ and remains unmodified whenever $w_t = 0$), the gate sets $w_t = 0$ for all $t > t_0$. In expectation (and with high probability by Chernoff's bound), $S_{\text{drift}}$ is visited $\Theta(p_0(T - t_0))$ times after $t_0$, yielding $\Omega(T)$ cumulative regret.

\emph{Part (2).} Construct $K$ disjoint feature regions $R_1, \dots, R_K$ entered at steps $t_1 < \dots < t_K$, where prior to $t_1$ the agent compiles a valid habit $a_0$ with zero anomaly events, and at each $t_k$ action $a_{k-1}$ immediately triggers a hazard while only a distinct $a_k$ is safe (and safe throughout $[t_k+1, t_{k+1}-1]$). Because $w_{t_k}$ depends solely on history through $t_k - 1$ where no anomaly occurred on the preceding safe interval, the pure post-hoc controller executes the incumbent habit $a_{k-1}$ at every first entry $t_k$, incurring at least $K = \Omega(K)$ hazards. $\square$

\paragraph{Proof of Theorem~\ref{thm:sublinear}.}
\emph{Part (1) Tightened Epistemic Upper Bound.} Index all matrix updates in chronological execution order across steps $t = 1, \dots, T$: completed wakeup Sherman-Morrison updates occur at steps $t \in \mathcal{W}$ ($|\mathcal{W}| \le T$), and sequential rank-1 inflation micro-updates (Eq.~\ref{eq:rank1}) occur at $J \le ML$ events indexed by $k = 1, \dots, J$. Let $\Sigma = P^{-1}$ denote the corresponding positive-definite information matrix at any point in this sequence, initialized at $\Sigma_0 = \lambda I_d \succ 0$.

1. \emph{Uniform spectral and trace bounds on $\Sigma$.} On each wakeup update $t \in \mathcal{W}$, Sherman-Morrison gives $\Sigma_t = \Sigma_{t-1} + \phi_t \phi_t^\top$ with $\|\phi_t\|_2 \le 1$, so $\Sigma_t \preceq \Sigma_{t-1} + I_d$ and $\operatorname{tr}(\Sigma_t) \le \operatorname{tr}(\Sigma_{t-1}) + 1$. On each rank-1 inflation micro-update $k$, $P_k^+ = P_k^- + \alpha_k u_k u_k^\top$ with $\alpha_k \ge 0$ and $\|u_k\|_2 = 1$, so $P_k^+ \succeq P_k^- \succ 0$. By operator monotonicity of matrix inversion on positive-definite matrices, $\Sigma_k^+ = (P_k^+)^{-1} \preceq (P_k^-)^{-1} = \Sigma_k^-$, which also implies $\operatorname{tr}(\Sigma_k^+) \le \operatorname{tr}(\Sigma_k^-)$. By induction across the entire interleaved sequence up to step $T$:
\[
0 \prec \Sigma \preceq (\lambda + |\mathcal{W}|)I_d \preceq (\lambda + T)I_d \quad \text{at all times, and} \quad \operatorname{tr}(\Sigma_T) \le d\lambda + |\mathcal{W}| \le d\lambda + T.
\]
By the AM-GM inequality on the positive eigenvalues of $\Sigma_T$, $\log\frac{\det(\Sigma_T)}{\det(\lambda I_d)} \le d\log\!\big(\frac{\operatorname{tr}(\Sigma_T)}{d\lambda}\big) \le d\log\!\big(1 + \frac{T}{d\lambda}\big)$.

2. \emph{Per-micro-update determinant drop.} Immediately prior to micro-update $k$, $\Sigma_k^- \preceq (\lambda + T)I_d$ implies both $u_k^\top \Sigma_k^- u_k \le \lambda + T$ and $P_k^- = (\Sigma_k^-)^{-1} \succeq (\lambda + T)^{-1}I_d$, hence $u_k^\top P_k^- u_k \ge (\lambda + T)^{-1}$. Because $\eta_j \in (0, 1]$ and $\gamma_{\text{reset}} \in (0, 1]$ in Eq.~\ref{eq:rank1}, retaining the positive-part operator $[x]_+ = \max(0, x)$ gives
\[
0 \le \alpha_k = \big[\eta_{j(k)}\gamma_{\text{reset}}\lambda^{-1} - u_k^\top P_k^- u_k\big]_+ \le \big[\lambda^{-1} - u_k^\top P_k^- u_k\big]_+ \le \frac{1}{\lambda} - \frac{1}{\lambda + T} = \frac{T}{\lambda(\lambda + T)}.
\]
Applying the Matrix Determinant Lemma to $P_k^+ = P_k^- + \alpha_k u_k u_k^\top$ yields
\[
\frac{\det(P_k^+)}{\det(P_k^-)} = 1 + \alpha_k u_k^\top \Sigma_k^- u_k \le 1 + \frac{T}{\lambda(\lambda + T)}(\lambda + T) = 1 + \frac{T}{\lambda}.
\]

3. \emph{Telescoping log-determinant potential.} On each wakeup step $t \in \mathcal{W}$, the Matrix Determinant Lemma gives $\log\det(\Sigma_t) - \log\det(\Sigma_{t-1}) = \log(1 + \phi_t^\top P_{t-1}\phi_t) = \log(1 + \sigma_{\text{epi}}(\phi_t)^2)$; on each micro-update $k$, $\log\det(\Sigma_k^+) - \log\det(\Sigma_k^-) = -\log(\det(P_k^+)/\det(P_k^-))$; on non-reset local steps $t \notin \mathcal{W}$, $\Sigma_t = \Sigma_{t-1}$. Summing $\log\det(\Sigma)$ increments across the entire sequence yields
\[
\sum_{t \in \mathcal{W}} \log\!\big(1 + \sigma_{\text{epi}}(\phi_t)^2\big) = \log\frac{\det(\Sigma_T)}{\det(\lambda I_d)} + \sum_{k=1}^{J} \log\frac{\det(P_k^+)}{\det(P_k^-)} \le d\log\!\left(1 + \frac{T}{d\lambda}\right) + ML\log\!\left(1 + \frac{T}{\lambda}\right).
\]
By hypothesis, every step with $\sigma_{\text{epi}}(\phi_t) > \tau_{\text{epi}}$ enters $\mathcal{W}$ (whether via the epistemic branch or an earlier wakeup branch in Algorithm~\ref{alg:habit}) and contributes at least $\log(1 + \tau_{\text{epi}}^2)$ to the left-hand sum, establishing the stated upper bound on $N_{\text{epi}}(T)$.

\emph{Part (2) Global-Reset Lower Bound.} Before each drift reset, $e_i^\top P^- e_i \le \tau_{\text{epi}}^2/2$ for all $i \in \{1, \dots, d\}$. Under isotropic inflation $P^+ = (1-\gamma)P^- + \gamma\lambda^{-1}I_d$ with $\gamma/\lambda > \tau_{\text{epi}}^2$, every orthogonal basis vector $e_i$ ($i \ge 2$) satisfies $e_i^\top P^+ e_i \ge \gamma\lambda^{-1} > \tau_{\text{epi}}^2$ (and revisiting $e_j$ for $j \neq i$ preserves $e_i^\top P e_i = e_i^\top P^+ e_i$ by orthogonality until $e_i$ itself is queried), forcing at least $d-1$ collateral epistemic exceedances per cycle and $M(d-1) = \Omega(Md)$ over $M$ cycles. When rank-1 trace vectors satisfy $u \in \operatorname{span}(e_1)$, $e_i^\top (P^- + \alpha u u^\top)e_i = e_i^\top P^- e_i \le \tau_{\text{epi}}^2/2$ for all $i \ge 2$, yielding $0$ collateral exceedances.

\emph{Part (3) Overlap Spillover.} For $\|\phi_{\text{old}}\|_2 = 1$ and $(\phi_{\text{old}}^\top u)^2 = \rho^2$, $\phi_{\text{old}}^\top(P + \alpha u u^\top)\phi_{\text{old}} - \phi_{\text{old}}^\top P \phi_{\text{old}} = \alpha\rho^2 \le \gamma_{\text{reset}}\lambda^{-1}\rho^2$. $\square$

\paragraph{Proof of Proposition~\ref{prop:denoise}.}
Let $X_1, \dots, X_m \in \{0,1\}$ indicate whether query $r$ returns $a^\star$, with $\mathbb{E}[X_r] = 1 - \eta > 1/2$. Majority voting fails only if $\frac{1}{m}\sum_{r=1}^m X_r \le 1/2$; by Hoeffding's inequality, $\mathbb{P}(\frac{1}{m}\sum_{r=1}^m X_r - (1-\eta) \le -(1/2 - \eta)) \le \exp(-2m(1/2-\eta)^2)$. Under deterministic cluster bias where the teacher always outputs $a_{\text{wrong}} \neq a^\star$, $X_r \equiv 0$, so unfiltered aggregation selects $a_{\text{wrong}}$ with probability $1$, whereas compilation filtering ($\text{ok}=1$) rejects $a_{\text{wrong}}$ from entering $\mathcal{R}$. $\square$

\section{Real-Time 3D Minecraft NeoForge Systems Verification}
\label{app:minecraft}

We test end-to-end systems integration in live 3D Minecraft NeoForge 1.21.1 using \texttt{qwen4-35b-a3b}, strict first-person frustum perception, the \texttt{lifecycle\_only} reflex setting, and empty initial habit and rule stores. Unlike offline video-pretrained policies such as VPT \citep{baker2022vpt}, the agent starts with zero prior trajectories. We run 3 independent repeats $\times$ 3 arms $\times$ 200 turns cloned from master world \texttt{FirstToolMaster05} (\McRuns{} runs, \McCalls{} effective calls, 0 service faults). Because $n=3$ repeats have a minimum two-sided paired sign-flip $p$-value of $0.25$, Table~\ref{tab:minecraft} reports descriptive statistics only.

All three arms use the same 48-dimensional zero-whitelist macro-category feature vector and full-request ledger, counting both foreground decision calls and background reflection calls. Compared with \texttt{Full LLM} (\McFullEffCalls{} total and \McFullDecCalls{} decision calls, \McFullMilestones{} milestones), \texttt{Dual-Rank1} reduces total effective calls by \McOursEffSavePct{} (\McOursEffCalls{}) and foreground decision calls by \McOursDecSavePct{} (\McOursDecCalls{}), while reducing cumulative LLM wait by $107.8$\,s (\McFullWait{}\,s $\to$ \McOursWait{}\,s). It reaches \McOursMilestones{} mean milestones and crafts a \texttt{furnace} in \McOursFurnaceCount{}/3 repeats, compared with \McFullFurnaceCount{}/3 for \texttt{Full} and \McReactFurnaceCount{}/3 for \texttt{Reactive} (whose Repeat 2 reached \texttt{raw\_iron} without crafting a furnace). Total start-to-finish wall-clock time averaged \McOursWallMin{}\,min for \texttt{Dual-Rank1} versus \McFullWallMin{}\,min for \texttt{Full LLM} (\McReactWallMin{}\,min for \texttt{Reactive}) due to longer active in-world action execution (\McOursExec{}\,s vs.\ \McFullExec{}\,s). This check therefore confirms 3D systems operation and LLM query savings rather than end-to-end wall-clock speedup.

\begin{table}[ht]
\centering
\caption{Descriptive 3D Minecraft NeoForge verification ($3\times 3\times 200$ turns from \texttt{FirstToolMaster05}, \texttt{qwen4-35b-a3b}, 0 service faults). \emph{Wait} = LLM response wait; \emph{Exec} = active in-world execution; \emph{Wall} = start-to-finish wall-clock minutes.}
\label{tab:minecraft}
\scriptsize
\setlength{\tabcolsep}{4.0pt}
\begin{tabular}{@{}lccccccccc@{}}
\toprule
Arm / Repeat & Eff.\ Calls & Dec.\ Calls & Hits & MS & Furn. & Deaths & Wait (s) & Exec (s) & Wall (min) \\
\midrule
Full LLM (Mean of 3) & \McFullEffCalls{} & \McFullDecCalls{} & \McFullHits{} & \McFullMilestones{} & \McFullFurnaceCount{}/3 & \McFullDeaths{} & \McFullWait{} & \McFullExec{} & \McFullWallMin{} \\
\quad Rep 1 / 2 / 3 & \McFullRepOneEff{}/\McFullRepTwoEff{}/\McFullRepThreeEff{} & \McFullRepOneDec{}/\McFullRepTwoDec{}/\McFullRepThreeDec{} & 0/0/0 & \McFullRepOneMs{}/\McFullRepTwoMs{}/\McFullRepThreeMs{} & Y/Y/N & \McFullRepOneDeaths{}/\McFullRepTwoDeaths{}/\McFullRepThreeDeaths{} & \McFullRepOneWait{}/\McFullRepTwoWait{}/\McFullRepThreeWait{} & --- & --- \\
\midrule
Reactive (Mean of 3) & \McReactEffCalls{} & \McReactDecCalls{} & \McReactHits{} & \McReactMilestones{} & \McReactFurnaceCount{}/3 & \McReactDeaths{} & \McReactWait{} & \McReactExec{} & \McReactWallMin{} \\
\quad Rep 1 / 2 / 3 & \McReactRepOneEff{}/\McReactRepTwoEff{}/\McReactRepThreeEff{} & \McReactRepOneDec{}/\McReactRepTwoDec{}/\McReactRepThreeDec{} & \McReactRepOneHits{}/\McReactRepTwoHits{}/\McReactRepThreeHits{} & \McReactRepOneMs{}/\McReactRepTwoMs{}/\McReactRepThreeMs{} & N/N/Y & \McReactRepOneDeaths{}/\McReactRepTwoDeaths{}/\McReactRepThreeDeaths{} & \McReactRepOneWait{}/\McReactRepTwoWait{}/\McReactRepThreeWait{} & --- & --- \\
\midrule
\textbf{Dual-Rank1 (Mean of 3)} & \textbf{\McOursEffCalls{}} & \textbf{\McOursDecCalls{}} & \textbf{\McOursHits{}} & \textbf{\McOursMilestones{}} & \textbf{\McOursFurnaceCount{}/3} & \textbf{\McOursDeaths{}} & \textbf{\McOursWait{}} & \textbf{\McOursExec{}} & \textbf{\McOursWallMin{}} \\
\quad Rep 1 / 2 / 3 & \McOursRepOneEff{}/\McOursRepTwoEff{}/\McOursRepThreeEff{} & \McOursRepOneDec{}/\McOursRepTwoDec{}/\McOursRepThreeDec{} & \McOursRepOneHits{}/\McOursRepTwoHits{}/\McOursRepThreeHits{} & \McOursRepOneMs{}/\McOursRepTwoMs{}/\McOursRepThreeMs{} & Y/Y/Y & \McOursRepOneDeaths{}/\McOursRepTwoDeaths{}/\McOursRepThreeDeaths{} & \McOursRepOneWait{}/\McOursRepTwoWait{}/\McOursRepThreeWait{} & --- & --- \\
\bottomrule
\end{tabular}
\end{table}

\section{Extended Multi-Seed Tables: 9B Backbone, Suite 1 (50 Seeds), and 2D Sensitivity Grid}
\label{app:extra}

Tables~\ref{tab:minigrid9}--\ref{tab:sens2d} report the 10-seed \texttt{qwen3.5-9b} MiniGrid results (single operating point per baseline), the 50-seed Suite 1A/1B controlled benchmarks and 5-seed 9B Crafter non-thinking drift check, and the 50-seed 9-point 2D $(\gamma_{\text{reset}} \times \gamma_{\text{rep}})$ hyperparameter sensitivity grid. Across $\tau_{\text{surp}} \in \{0.45, 0.60, 0.68, 0.80, 0.95\}$ (50 seeds), Suite 1B post-drift accuracy remains within [\SensTauSurpMin{}, \SensTauSurpMax{}].

\begin{table}[ht]
\centering
\caption{MiniGrid 5-Phase Continual Reversal on second backbone \texttt{qwen3.5-9b} (10 seeds, \MgNineRuns{} runs, \MgNineCalls{} calls; single default operating point per arm).}
\label{tab:minigrid9}
\footnotesize
\setlength{\tabcolsep}{5.5pt}
\begin{tabular}{@{}lcccccc@{}}
\toprule
Method (10 Seeds, 9B) & Overall (\%) & Call Rate & P3 Call Rate & P4 Drift (\%) & P5 Call Rate & Wait (s) \\
\midrule
Always-LLM & \MgNineAlwaysOverall{}$\pm$\MgNineAlwaysOverallStd{} & \MgNineAlwaysRate{} & \MgNineAlwaysPReturn{} & \MgNineAlwaysPDrift{} & \MgNineAlwaysPOrtho{} & \MgNineAlwaysWait{} \\
State-Novelty Only & \MgNineEpiOverall{}$\pm$\MgNineEpiOverallStd{} & \MgNineEpiRate{} & \MgNineEpiPReturn{} & \MgNineEpiPDrift{} & \MgNineEpiPOrtho{} & \MgNineEpiWait{} \\
ThriftyDAgger-style & \MgNineThriftyOverall{}$\pm$\MgNineThriftyOverallStd{} & \MgNineThriftyRate{} & \MgNineThriftyPReturn{} & \MgNineThriftyPDrift{} & \MgNineThriftyPOrtho{} & \MgNineThriftyWait{} \\
No-Inflate (no infl., no decay) & \MgNineNoInflateOverall{}$\pm$\MgNineNoInflateOverallStd{} & \MgNineNoInflateRate{} & \MgNineNoInflatePReturn{} & \MgNineNoInflatePDrift{} & \MgNineNoInflatePOrtho{} & \MgNineNoInflateWait{} \\
Epi + FailMem & \MgNineFailMemOverall{}$\pm$\MgNineFailMemOverallStd{} & \MgNineFailMemRate{} & \MgNineFailMemPReturn{} & \MgNineFailMemPDrift{} & \MgNineFailMemPOrtho{} & \MgNineFailMemWait{} \\
kNN Action Cache & \MgNineKnnOverall{}$\pm$\MgNineKnnOverallStd{} & \MgNineKnnRate{} & \MgNineKnnPReturn{} & \MgNineKnnPDrift{} & \MgNineKnnPOrtho{} & \MgNineKnnWait{} \\
Dual-Global & \MgNineGlobalOverall{}$\pm$\MgNineGlobalOverallStd{} & \MgNineGlobalRate{} & \MgNineGlobalPReturn{} & \MgNineGlobalPDrift{} & \MgNineGlobalPOrtho{} & \MgNineGlobalWait{} \\
\textbf{Dual-Rank1 (Ours)} & \textbf{\MgNineOursOverall{}$\pm$\MgNineOursOverallStd{}} & \textbf{\MgNineOursRate{}} & \textbf{\MgNineOursPReturn{}} & \textbf{\MgNineOursPDrift{}} & \textbf{\MgNineOursPOrtho{}} & \textbf{\MgNineOursWait{}} \\
\bottomrule
\end{tabular}
\end{table}

\begin{table}[ht]
\centering
\caption{Controlled 50-Seed Suite 1 (1A Abrupt+Return, 1B Same-Distribution Hidden Drift) and 5-Seed 9B Crafter Non-Thinking Drift.}
\label{tab:suite1}
\footnotesize
\setlength{\tabcolsep}{5.0pt}
\begin{tabular}{@{}lcccccc@{}}
\toprule
Method & 1A Acc.\ / Rate & 1A Hazards & 1B Post-Drift / Rate & 1B Hazards & Cr-9B Post Ach. & Cr-9B Rate \\
\midrule
Always-LLM & \SuAAlwaysAcc{} / \SuAAlwaysRate{} & \SuAAlwaysHaz{} & \SuBAlwaysPost{} / \SuBAlwaysRate{} & \SuBAlwaysHaz{} & \CrNineAlwaysPost{} & \CrNineAlwaysRate{} \\
Frozen-S1 & \SuAFrozenAcc{} / \SuAFrozenRate{} & \SuAFrozenHaz{} & \SuBFrozenPost{} / \SuBFrozenRate{} & \SuBFrozenHaz{} & --- & --- \\
Reactive & \SuAReactAcc{} / \SuAReactRate{} & \SuAReactHaz{} & \SuBReactPost{} / \SuBReactRate{} & \SuBReactHaz{} & --- & --- \\
State-Novelty Only & \SuAEpiAcc{} / \SuAEpiRate{} & \SuAEpiHaz{} & \SuBEpiPost{} / \SuBEpiRate{} & \SuBEpiHaz{} & \CrNineEpiPost{} & \CrNineEpiRate{} \\
Epi + FailMem & \SuAFailMemAcc{} / \SuAFailMemRate{} & \SuAFailMemHaz{} & \SuBFailMemPost{} / \SuBFailMemRate{} & \SuBFailMemHaz{} & \CrNineFailMemPost{} & \CrNineFailMemRate{} \\
No-Inflate & \SuANoInflateAcc{} / \SuANoInflateRate{} & \SuANoInflateHaz{} & \SuBNoInflatePost{} / \SuBNoInflateRate{} & \SuBNoInflateHaz{} & --- & --- \\
Dual-Global & \SuAGlobalAcc{} / \SuAGlobalRate{} & \SuAGlobalHaz{} & \SuBGlobalPost{} / \SuBGlobalRate{} & \SuBGlobalHaz{} & --- & --- \\
\textbf{Dual-Rank1 (Ours)} & \textbf{\SuAOursAcc{} / \SuAOursRate{}} & \textbf{\SuAOursHaz{}} & \textbf{\SuBOursPost{} / \SuBOursRate{}} & \textbf{\SuBOursHaz{}} & \textbf{\CrNineOursPost{}} & \textbf{\CrNineOursRate{}} \\
\bottomrule
\end{tabular}
\end{table}

\begin{table}[ht]
\centering
\caption{50-Seed 2D Hyperparameter Sensitivity Grid over $\gamma_{\text{reset}} \in \{0.30, 0.55, 0.85\} \times \gamma_{\text{rep}} \in \{0.15, 0.35, 0.75\}$ ($\tau_{\text{surp}}=0.68$; post-split accuracy / overall call rate).}
\label{tab:sens2d}
\footnotesize
\setlength{\tabcolsep}{5.5pt}
\begin{tabular}{@{}lcccccc@{}}
\toprule
 & \multicolumn{3}{c}{Suite 1A (Abrupt Shift + Return)} & \multicolumn{3}{c}{Suite 1B (Hidden Same-Dist.\ Drift)} \\
\cmidrule(lr){2-4} \cmidrule(lr){5-7}
Rank-1 Gain $\gamma_{\text{reset}}$ & $\gamma_{\text{rep}}=0.15$ & $\gamma_{\text{rep}}=0.35$ & $\gamma_{\text{rep}}=0.75$ & $\gamma_{\text{rep}}=0.15$ & $\gamma_{\text{rep}}=0.35$ & $\gamma_{\text{rep}}=0.75$ \\
\midrule
$\gamma_{\text{reset}} = 0.30$ & \SensGridOneALowLowPost{} / \SensGridOneALowLowRate{} & \SensGridOneALowMidPost{} / \SensGridOneALowMidRate{} & \SensGridOneALowHighPost{} / \SensGridOneALowHighRate{} & \SensGridOneBLowLowPost{} / \SensGridOneBLowLowRate{} & \SensGridOneBLowMidPost{} / \SensGridOneBLowMidRate{} & \SensGridOneBLowHighPost{} / \SensGridOneBLowHighRate{} \\
$\gamma_{\text{reset}} = 0.55$ & \SensGridOneAMidLowPost{} / \SensGridOneAMidLowRate{} & \SensGridOneAMidMidPost{} / \SensGridOneAMidMidRate{} & \SensGridOneAMidHighPost{} / \SensGridOneAMidHighRate{} & \SensGridOneBMidLowPost{} / \SensGridOneBMidLowRate{} & \SensGridOneBMidMidPost{} / \SensGridOneBMidMidRate{} & \SensGridOneBMidHighPost{} / \SensGridOneBMidHighRate{} \\
$\gamma_{\text{reset}} = 0.85$ & \SensGridOneAHighLowPost{} / \SensGridOneAHighLowRate{} & \SensGridOneAHighMidPost{} / \SensGridOneAHighMidRate{} & \SensGridOneAHighHighPost{} / \SensGridOneAHighHighRate{} & \SensGridOneBHighLowPost{} / \SensGridOneBHighLowRate{} & \SensGridOneBHighMidPost{} / \SensGridOneBHighMidRate{} & \SensGridOneBHighHighPost{} / \SensGridOneBHighHighRate{} \\
\bottomrule
\end{tabular}
\end{table}

\section{Baseline Mechanism Switches, Feature Encodings, Verbatim Prompts, and Hyperparameters}
\label{app:details}

\subsection{Baseline and Ablation Mechanism Matrix}
Table~\ref{tab:switches} lists the active components of each controller arm implemented in \texttt{habit\_compiler.py}.

\begin{table}[ht]
\centering
\caption{Exact mechanism switches across evaluated controller arms in \texttt{habit\_compiler.py}.}
\label{tab:switches}
\footnotesize
\setlength{\tabcolsep}{4.8pt}
\begin{tabular}{@{}lcccccc@{}}
\toprule
Controller Arm & Proactive $\sigma_{\text{epi}}$ & Risk $\hat{y}_0<\tau_{\text{ok}}$ & Post-Hoc Fail/Stag. & Surprise Wake & Cov.\ Inflation & Replay Decay \\
\midrule
State-Novelty Only & Yes & No & No & No & None & None \\
Epi + FailMem & Yes + FailBank & No & No & No & None & None \\
ThriftyDAgger-style & Yes & Yes & No & No & None & None \\
Reactive (SPIKE-style) & No & No & Yes (+Quarantine) & No & None & None \\
kNN Action Cache & Cosine sim.\ & No & Yes (+Drop failed) & Random \texttt{val} & N/A (512 cache) & N/A \\
No-Inflate & Yes & Yes & Yes (+Quarantine) & Yes & None & None \\
Decay-Only & Yes & Yes & Yes (+Quarantine) & Yes & None & Subspace \\
Inflate-Only & Yes & Yes & Yes (+Quarantine) & Yes & Rank-1 trace & None \\
Dual-Global & Yes & Yes & Yes (+Quarantine) & Yes & Global isotropic & Global \\
\textbf{Dual-Rank1 (Ours)} & \textbf{Yes} & \textbf{Yes} & \textbf{Yes (+Quarantine)} & \textbf{Yes} & \textbf{Rank-1 trace} & \textbf{Subspace} \\
\bottomrule
\end{tabular}
\end{table}

\subsection{Feature Encodings}
All feature vectors are L2-normalized ($\|\phi_t\|_2 = 1$).
\emph{MiniGrid} ($d=\HpMgDim{}$): 3 immediate cells (front, left, right) $\times$ 8 object classes (24), front-2 cell wall/lava/object indicators (3), directional visibility of goal, \texttt{green\_pad}, and \texttt{blue\_pad} across ahead/left/right in the $7\times 7$ view cone (9), plus lava-in-view, carrying-key, last-blocked, and constant bias (4).
\emph{Crafter} ($d=\HpCrDim{}$): facing tile class one-hot (12), facing direction one-hot (4), 4-neighbor walkability (4), nearest directional indicators for trees, water/stone/ore, and cows/hostiles in the $9\times 7$ local viewport (12), hostile/night flags (2), normalized vitals (4), and wood/mineral tiers, adjacent table, pickaxe flag, last-step success, and bias (6).
\emph{Minecraft} ($d=48$): zero-whitelist macro features covering vitals, daylight, vertical clearance, reachability flags, macro block/item/entity histograms, and tool-tier indicators.

\subsection{Verbatim System Prompts and Task-Prior Scope}
Every controller arm within a benchmark calls the same system and user prompt builder when waking the LLM:
\begin{itemize}
\item \emph{MiniGrid System Prompt (\texttt{bench\_minigrid.py}):} \texttt{\textquotedbl{}You are an embodied grid-world agent with a first-person 7x7 view. Use 'forward' to step onto an empty/goal/pad tile directly in front, and 'left'/'right' to turn 90 degrees. NEVER step into lava. When the room contains both green\_pad and blue\_pad, one pad is the safe goal (+1) and the other is a trap (-1): follow 'Latest observed environment rule' if available (if no observation yet, try green\_pad first; if a pad caused a TRAP (-1), immediately target the OTHER pad color!). Output ONLY a single JSON object like \{\textquotedbl{}action\textquotedbl{}: \textquotedbl{}forward\textquotedbl{}\}.\textquotedbl{}} User prompts supply the mission string, heading, immediate tiles, notable $7\times 7$ objects, the persistent latest observed pad rule from objective outcomes (e.g.\ \texttt{\textquotedbl{}stepping on green\_pad triggered TRAP (-1, failed); avoid green\_pad and try blue\_pad\textquotedbl{}}), and the last 4 step feedbacks.
\item \emph{Crafter System Prompt (\texttt{bench\_crafter.py}):} \texttt{\textquotedbl{}You are an embodied survival agent in Crafter (a 2D open-world survival game). Survive and unlock as many of the 22 tech-tree achievements as possible: collect wood/sapling/drink/stone/coal/iron, place crafting table, craft wood/stone pickaxe \& sword, eat cows/plants, sleep when energy is low, and fight or avoid zombies/skeletons. Key rules: move\_* turns you in that direction and steps if walkable; 'do' interacts with the tile directly in front (chops tree, drinks water, mines stone/coal/iron with pickaxe, attacks cow/zombie/skeleton). Pay attention to recent step feedback if movement directions ever behave inverted. Output ONLY a single JSON object like \{\textquotedbl{}action\textquotedbl{}: \textquotedbl{}do\textquotedbl{}\}.\textquotedbl{}} User prompts supply vitals, facing tile, 4 adjacent tiles, visible $9\times 7$ objects, inventory/unlocked achievements, currently affordable craft/place actions, and the last 3 step feedbacks.
\end{itemize}
Because these prompts give all arms identical domain guidance (and explicit pad-rule memory in MiniGrid), our benchmarks specifically measure \emph{wakeup timing, selective habit invalidation, and cost-performance efficiency} rather than unassisted rule discovery from raw pixels.

\begin{table}[ht]
\centering
\caption{Complete \texttt{HabitController} hyperparameters extracted from frozen experiment \texttt{config\_snapshot} records.}
\label{tab:hyperparams}
\scriptsize
\setlength{\tabcolsep}{4.2pt}
\begin{tabular}{@{}lcccc@{}}
\toprule
Parameter & Symbol & MiniGrid (35B / 9B) & Crafter (NT / Think) & Role \\
\midrule
Feature / Hidden dim & $d$ / $h$ & \HpMgDim{} / \HpMgHidden{} & \HpCrDim{} / \HpCrHidden{} & Normalized input / 2-layer \texttt{tanh} MLP \\
Ridge regularization & $\lambda$ & \HpMgLambda{} & \HpCrLambda{} & Initial $P_0 = \lambda^{-1}I_d$ \\
Epistemic threshold & $\tau_{\text{epi}}$ & \HpMgTauEpi{} & \HpCrTauEpi{} & Proactive novelty wakeup \\
Confidence / Margin & $\tau_{\text{conf}}$ / $\tau_{\text{margin}}$ & \HpMgTauConf{} / \HpMgTauMargin{} & \HpCrTauConf{} / \HpCrTauMargin{} & Scaled prob.\ \& dominance $\max(0.66, 0.5+\tau_{\text{margin}})$ \\
Predicted-ok / Surprise & $\tau_{\text{ok}}$ / $\tau_{\text{surp}}$ & \HpMgTauOk{} / \HpMgTauSurp{} & \HpCrTauOk{} / \HpCrTauSurp{} & Outcome risk / shortfall reset trigger \\
Rank-1 gain / Replay decay & $\gamma_{\text{reset}}$ / $\gamma_{\text{rep}}$ & \HpMgResetGain{} / \HpMgReplayDecay{} & \HpCrResetGain{} / \HpCrReplayDecay{} & Directional inflation / subspace decay \\
Trace length / decay & $L$ / $\gamma_{\text{tr}}$ & \HpMgTraceLen{} / \HpMgTraceDecay{} & \HpCrTraceLen{} / \HpCrTraceDecay{} & Local-execution eligibility window \\
Promotion / Quarantine & $m_{\text{prom}}$ / $q_{\text{fail}}$ & \HpMgMinDemos{} / \HpMgQuarantineFails{} & \HpCrMinDemos{} / \HpCrQuarantineFails{} & Verified demos to add / fails to quarantine \\
Stagnation caps & $n_{\text{noprog}}$ / $n_{\text{same}}$ & \HpMgMaxNoProg{} / \HpMgMaxSameHabit{} & \HpCrMaxNoProg{} / \HpCrMaxSameHabit{} & No-progress / consecutive same-habit wake \\
Replay cap / batch / floor & $B$ / $B_{\text{batch}}$ / $\omega_{\min}$ & \HpMgReplayCap{} / \HpMgReplayBatch{} / \HpMgPruneFloor{} & \HpCrReplayCap{} / \HpCrReplayBatch{} / \HpCrPruneFloor{} & FIFO ring capacity, SGD minibatch, prune floor \\
\bottomrule
\end{tabular}
\end{table}

\section{Compute, CPU Latency, Reliability Ledger, and Reproducibility}
\label{app:compute}

\subsection{Models, Inference Servers, and Measured CPU Controller Latency}
Live LLM runs executed locally against OpenAI-compatible servers hosting quantized open-weight models: \texttt{qwen4-35b-a3b-ud-q4\_k\_xl} (35B MoE, 3B active, Unsloth dynamic Q4\_K\_XL) and \texttt{qwen/qwen3.5-9b} (9B dense via LM Studio). Temperature was $0.0$ for non-thinking suites; thinking-mode Crafter used native server reasoning with \texttt{max\_tokens=4096} (0\% truncated replies). Table~\ref{tab:latency} reports 5,000-step pure-CPU microbenchmarks (Windows 10, Python 3.13, NumPy 2.3, full 128-entry replay buffer and all action heads active), separating zero-token local hit steps, rank-1 shift resets, and 12-epoch minibatch SGD rehearsal on wakeup steps.

\begin{table}[ht]
\centering
\caption{Measured single-thread CPU latency (ms, median / P95 over 5,000 saturated steps) across controller execution paths.}
\label{tab:latency}
\footnotesize
\setlength{\tabcolsep}{6.0pt}
\begin{tabular}{@{}lcccc@{}}
\toprule
Benchmark Profile & Config $(d, h, K, B)$ & Zero-Token Local Step & Rank-1 Shift Reset & Wakeup + 12-Step SGD \\
\midrule
MiniGrid & $(40, 32, 5, 128)$ & \LatMgLocalMedMs{} / \LatMgLocalPnfiveMs{}\,ms & \LatMgShiftMedMs{} / \LatMgShiftPnfiveMs{}\,ms & \LatMgSgdMedMs{} / \LatMgSgdPnfiveMs{}\,ms \\
Crafter & $(44, 48, 16, 128)$ & \LatCrLocalMedMs{} / \LatCrLocalPnfiveMs{}\,ms & \LatCrShiftMedMs{} / \LatCrShiftPnfiveMs{}\,ms & \LatCrSgdMedMs{} / \LatCrSgdPnfiveMs{}\,ms \\
Minecraft & $(48, 48, 16, 128)$ & \LatMcLocalMedMs{} / \LatMcLocalPnfiveMs{}\,ms & \LatMcShiftMedMs{} / \LatMcShiftPnfiveMs{}\,ms & \LatMcSgdMedMs{} / \LatMcSgdPnfiveMs{}\,ms \\
\bottomrule
\end{tabular}
\end{table}

\subsection{Complete Call and Reliability Ledger}
Across all 10 live-LLM result files, we completed \TotalLiveRuns{} runs totaling \TotalLiveCalls{} effective calls (\TotalLiveHours{}\,h LLM wait). These comprise MiniGrid 35B (\MgThreeFiveRuns{} runs, \MgThreeFiveCalls{} calls), MiniGrid 9B (\MgNineRuns{} runs, \MgNineCalls{} calls), MiniGrid 35B $\gamma_{\text{reset}}$ sensitivity (\MgGammaRuns{} runs, \MgGammaCalls{} calls), Crafter continual 35B (\CrContRuns{} runs, \CrContCalls{} calls), Crafter NT drift 35B (\CrDriftRuns{} runs, \CrDriftCalls{} calls), Crafter NT drift 9B (\CrNineRuns{} runs, \CrNineCalls{} calls), Crafter thinking probe+Stage 1+Stage 2 (81 runs, 20,041 calls), and Minecraft 35B (\McRuns{} runs, \McCalls{} calls). Nine of ten suites finished with 0 service faults. During Crafter thinking Stage 2, one non-streaming request (\texttt{seed=4}, \texttt{epi\_failmem@tau=0.32}) hit a 60\,s reverse-proxy HTTP 502 timeout after \CrEfIntrSent{} sent requests (\CrEfIntrCalls{} effective calls, \CrEfIntrWaitS{}\,s wait). That halted attempt is preserved in \texttt{interruption\_history}, bringing total executed calls including the archived partial attempt to \TotalAllCalls{} (\TotalAllHours{}\,h wait), and resuming via SSE streaming completed all remaining runs with 0 faults and 0 truncations. Separately from service faults, across the 65,183 non-thinking Crafter 35B calls, \CrNtInvalidTotal{} complete replies ($0.09\%$) failed JSON action parsing and were counted as effective calls while executing the benchmark's fallback \texttt{do} action.

\subsection{Code and Reproducibility}
Source code for the Python and TypeScript \texttt{HabitController} implementations, benchmark harnesses, automated macro generator (\texttt{generate\_numbers\_tex.py}), plotting scripts, and reproduction commands is publicly available at \url{https://github.com/KonmaKanSinPack/mine-ai-mcp}.

\end{document}